\documentclass[10pt,twocolumn,letterpaper]{article}

\usepackage[pagenumbers]{cvpr} 

\usepackage{cuted} 

\usepackage{currfile} 

\usepackage{caption} 
\definecolor{cvprblue}{rgb}{0.21,0.49,0.74}
\usepackage[pagebackref,breaklinks,colorlinks,allcolors=cvprblue]{hyperref}

\def\confName{CVPR}
\def\confYear{2027}

\usepackage{amsmath}   
\usepackage{amssymb}   
\usepackage{amsthm}    
\usepackage{natbib}    
\usepackage{enumitem}  
\usepackage{booktabs, array, multirow}
\usepackage{graphicx}
\usepackage{xcolor}
\usepackage{microtype}
\usepackage[numbers,sort&compress]{natbib}
\usepackage{adjustbox}

\usepackage{booktabs}
\usepackage{multirow}
\usepackage{makecell}
\usepackage{graphicx}
\usepackage[most]{tcolorbox}
\usepackage{listings}
\tcbuselibrary{listings, breakable, skins}
\definecolor{promptbase}{gray}{0.45}
\definecolor{promptadd}{HTML}{1F5FAD}
\definecolor{promptph}{HTML}{B3261E}

\newtcblisting{promptbase}[1]{
  enhanced, breakable, listing only, listing options={style=prompt},
  colback=white, colframe=promptbase, colbacktitle=promptbase!12, coltitle=black,
  fonttitle=\sffamily\scriptsize\bfseries, title={#1},
  boxrule=0.5pt, arc=1pt, left=3pt, right=3pt, top=2pt, bottom=2pt,
}
\newtcblisting{promptadd}[1]{
  enhanced, breakable, listing only, listing options={style=prompt},
  colback=promptadd!3, colframe=promptadd, colbacktitle=promptadd!15, coltitle=black,
  fonttitle=\sffamily\scriptsize\bfseries, title={#1},
  boxrule=0.8pt, arc=1pt, left=3pt, right=3pt, top=2pt, bottom=2pt,
}
\usepackage{amsmath,amssymb}
\usepackage{booktabs,array}
\usepackage{graphicx}
\usepackage{float}
\usepackage{microtype}
\usepackage[numbers,sort&compress]{natbib}

\usepackage{tikz}
\usetikzlibrary{arrows.meta,positioning}
\usepackage{needspace}

\lstdefinestyle{prompt}{
    basicstyle=\ttfamily\scriptsize,
    breaklines=true,
    breakatwhitespace=false,
    columns=fullflexible,
    keepspaces=true,
    showstringspaces=false,
    frame=single,
    rulecolor=\color{black!25},
    xleftmargin=3pt,
    xrightmargin=3pt,
    framesep=5pt,
    aboveskip=6pt,
    belowskip=6pt
}
\usepackage{upquote}

\lstdefinestyle{policyPrompt}{
    basicstyle=\ttfamily\scriptsize,
    breaklines=true,
    breakatwhitespace=false,
    breakindent=0pt,
    breakautoindent=false,
    columns=fullflexible,
    keepspaces=true,
    showstringspaces=false,
    upquote=true,
    frame=single,
    rulecolor=\color{black!25},
    backgroundcolor=\color{black!2},
    framesep=4pt,
    xleftmargin=3pt,
    xrightmargin=3pt,
    aboveskip=4pt,
    belowskip=4pt,
    tabsize=2
}

\definecolor{sohyuncolor}{RGB}{30, 100, 200}
\definecolor{tongcolor}{RGB}{180, 60, 120}
\definecolor{someonecolor}{RGB}{20, 140, 90}

\DeclareTextCommand{\textquotedbl}{OT1}{\char34}

\title{Understanding Active Perception in MLLM-Based Robot Policies}

\author{
Sohyun An$^{1}$,
Tong Xie$^{1}$,
Cho-Jui Hsieh$^{1,2}$\\[1em]
$^{1}$University of California, Los Angeles
\qquad
$^{2}$Arena\\[0.5em]
{\tt\small
sohyun0423@cs.ucla.edu,
tongxie@cs.ucla.edu,
chohsieh@cs.ucla.edu,
}
}

\begin{document}
\maketitle
\begin{abstract}
General-purpose multimodal large language models (MLLMs) have emerged as promising robot policies, yet their ability to perform reliable robotic manipulation remains limited. Despite evolving visual information needs during manipulation, existing MLLM-based robot policies predominantly rely on predefined viewpoints. In this work, we explore active perception as part of the MLLM's decision-making process, allowing the model itself to determine whether and from which viewpoints to acquire additional observations, without additional policy training. Assuming access to the complete environment state for view generation, active perception improves task success rates from 22.4\% to 56.5\% on 17 RoboLab tasks and from 26.7\% to 51.7\% on 6 Ditto-Bench Hard tasks. Without access to the complete environment state, as is typical in real-world settings, RGB-D-based view generation retains much of the improvement (49.4\% on RoboLab). 
We find that the policy identifies context-dependent visual information needs and selects viewpoints accordingly, with approximately 80\% of requested views adequately revealing the intended targets and 15\% partially revealing them. Beyond target visibility, 88\% of requested views provide visual information complementary to existing observations. The policy leverages acquired visual evidence in action decisions, with active perception improving action success across manipulation phases and enabling more effective failure recovery. Nevertheless, failure cases reveal persistent limitations in visual interpretation, embodiment-aware planning, and reasoning about manipulation affordances.
The project website is available at \url{https://cownowan.github.io/mllm-active-perception/}.
\end{abstract}
\vspace{-0.1in}    
\begin{figure*}[!t]
    \centering
    \includegraphics[width=\linewidth]{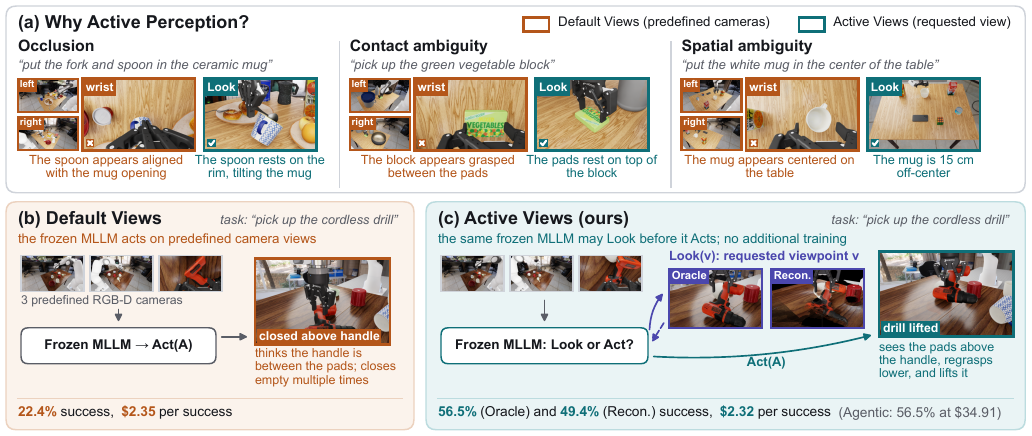}
    \caption{
    \textbf{Active perception in MLLM-based robot policies.}
    (a) Observations from predefined viewpoints may obscure task-relevant visual evidence due to occlusion, contact ambiguity, and spatial ambiguity, whereas actively requested views can reveal such evidence.
    (b) Without active perception, the MLLM generates physical actions based on predefined views, repeatedly attempting to grasp the drill without correctly identifying the gripper--object relationship.
    (c) With active perception, the same frozen MLLM determines whether and from which viewpoints to acquire additional observations before acting, enabling it to adjust its grasp based on the acquired visual evidence.
    Across 17 selected RoboLab tasks, active perception improves task success from 22.4\% to 56.5\% at a comparable API cost per success, without additional policy training.
    Generating requested views from existing RGB-D measurements retains much of this improvement, achieving 49.4\% success.
    }
    \label{fig:teaser}
\end{figure*}

\section{Introduction}
\label{sec:introduction}

Recent studies have increasingly explored the paradigm of \emph{MLLM-as-a-Policy}, in which general-purpose multimodal large language models (MLLMs) directly generate executable robot actions without additional robot policy training~\citep{yang2026astranomy,zhang2026unexpected,zhou2026gptgear,liu2026roboiclembodiedincontextlearning,jia2026agentpolicyroboticmanipulation}. In this paradigm, MLLMs generate physical actions conditioned on visual observations, language instructions, and robot states, and make subsequent decisions based on observations updated after action execution. This paradigm offers a promising avenue for leveraging the visual understanding and reasoning capabilities of general-purpose MLLMs, yet reliable robotic manipulation remains challenging~\citep{yang2026astranomy,zhang2026unexpected}. These challenges may stem not only from limitations in the models' reasoning and action generation capabilities, but also from insufficient access to the visual information necessary for physical decision-making~\citep{wang2026spatialharness}.

The visual information required for robotic manipulation varies with the current physical context and the intended action. For instance, approaching an object requires information about object and scene properties, whereas grasping depends more heavily on understanding gripper--object relationships. Nevertheless, existing MLLM-based robot policies predominantly rely on observations from predefined viewpoints, irrespective of their evolving information needs. As illustrated in \Cref{fig:teaser}(a), occlusions and ambiguities in contact states and spatial relationships can prevent predefined views from revealing the visual evidence needed to assess the current physical state~\citep{chuang2025active}. Additional observations from contextually appropriate viewpoints can provide the missing evidence and help resolve such ambiguities. This motivates robot policies that actively determine which observations to acquire according to their current manipulation context and information needs, rather than relying solely on predefined viewpoints.

To address the limitations of partial observability, robotics research has extensively investigated \emph{active perception}, which concerns the purposeful acquisition of task-relevant information~\citep{bajcsy1988active,bajcsy2018revisiting}. Recent studies have incorporated active perception into learned robotic manipulation policies, including vision-language-action (VLA) models, through learned camera control or dedicated viewpoint selection mechanisms~\citep{liu2026sapave,liu2026activevla,bai2026tvve,xiong2025visioninaction}. Meanwhile, the emerging paradigm of using general-purpose MLLMs as robot policies offers an alternative avenue for active perception: leveraging the model's own reasoning capabilities to determine which observations to acquire, without learning or designing a dedicated viewpoint selection policy. Existing studies on MLLM-based robot policies have supported spatial reasoning through perceptual tools that extract geometric information from available observations~\citep{li2026robo,zhou2026gptgear} or by constructing complementary viewpoints prior to task execution~\citep{wang2026spatialharness}. However, how active perception can be formulated within the decision-making process of MLLM-based robot policies and how it affects manipulation performance remain underexplored. In particular, there is limited empirical understanding of whether general-purpose MLLMs can themselves determine which observations to acquire in response to evolving manipulation contexts and how the acquired visual information contributes to subsequent physical decisions.

In this work, we explore these questions by incorporating visual observation acquisition into the decision space of an MLLM-based robot policy. At each decision step, the model can either execute a physical action based on the available observations or directly specify a viewpoint to acquire an additional observation without altering the physical state of the environment. As illustrated in \Cref{fig:teaser}(b--c), this formulation allows the same MLLM to coordinate visual information acquisition and physical actions throughout manipulation, without additional policy training or a dedicated viewpoint selection mechanism.

We first evaluate the effectiveness of active perception across two robotic manipulation benchmarks. Assuming access to the complete environment state for generating requested observations, active perception substantially improves task success rates from 22.4\% to 56.5\% across 17 selected RoboLab tasks~\citep{yang2026robolab} and from 26.7\% to 51.7\% across six Ditto-Bench Hard tasks~\citep{long2026astra}. Comparisons with preselected complementary viewpoints and automatically updated gripper-relative viewpoints highlight the importance of policy-directed viewpoint selection beyond simply providing additional observations. Since the complete environment state is generally unavailable in real-world settings, we further evaluate an observation-generation setting in which requested views are rendered from scenes reconstructed using existing RGB-D measurements. Even under this constraint, active perception retains much of its performance improvement, achieving a success rate of 49.4\% on RoboLab.

Beyond aggregate manipulation performance, we examine what visual information the policy seeks throughout manipulation and how it utilizes the acquired information in subsequent decisions. We find that the policy dynamically requests different types of visual information depending on the manipulation phase and the outcome of the preceding action. Approximately 80\% of selected views adequately reveal the intended targets, while another 15\% partially reveal them. Moreover, 88\% of the additional views provide complementary visual information relative to previously available observations. Our qualitative analysis illustrates how acquired visual evidence provides spatial information for determining action parameters, supports judgments of whether the current state is suitable for action execution, and guides subsequent observation decisions to resolve remaining uncertainty. The benefits of active perception are also reflected in individual physical action outcomes, with higher action success rates across grasping, lifting, transport, and placement. Active perception further enables more effective recovery from grasp failures, with higher recovery rates within the same number of additional grasp attempts and an increase in the eventual recovery rate from 56\% to 80\%.

Nevertheless, improved access to visual information does not guarantee successful manipulation. Our analysis of failure cases reveals that even when relevant visual evidence is available, the model may misinterpret it, generate actions that insufficiently account for the robot's body geometry and kinematic constraints, or select manipulation strategies ill-suited to object geometry and physical properties. These findings highlight persistent challenges in visual interpretation, embodiment-aware planning, and reasoning about manipulation affordances.

By investigating active perception, this work reveals both the manipulation potential and limitations of general-purpose MLLMs, highlighting the importance of the interplay between perception and action in understanding and advancing MLLM-based robot policies.
\section{Related Work}
\label{sec:related_work}

\noindent\textbf{General-Purpose MLLMs as Robot Policies.}
Early studies leveraged the reasoning capabilities of language models for robotic manipulation by generating executable control programs or formulating objectives and constraints grounded in 3D space~\citep{liang2023codeaspolicies,huang2023voxposer,huang2024rekepspatiotemporalreasoningrelational}. Environmental feedback has also been incorporated into language-model-based planning to adapt subsequent actions during execution~\citep{huang2023innermonologue}. Embodied multimodal models~\citep{driess2023palme} and trained vision-language-action (VLA) models~\citep{zitkovich2023rt2,kim2025openvla} have further integrated visual understanding with robot control. More recently, general-purpose MLLMs have been explored as robot policies that directly generate executable physical actions without additional policy training. These studies have investigated the roles of action representations, geometric information, and decision history in manipulation performance~\citep{yang2026astranomy,zhou2026gptgear}, and evaluated the capabilities and limitations of general-purpose MLLMs on manipulation tasks requiring complex spatial reasoning and physical interactions~\citep{zhang2026unexpected,long2026astra}. However, these policies predominantly determine physical actions based on given visual observations. We extend this line of research by incorporating visual information acquisition into the policy's decision space and investigating how this capability affects robotic manipulation.

\newpage
\noindent\textbf{Active Perception for Robotic Manipulation.}
Active perception considers the acquisition of task-relevant information an integral part of the perception--action process~\citep{bajcsy1988active,aloimonos1988activevision,bajcsy2018revisiting}. Recent studies in robotic manipulation have incorporated active perception into learned manipulation policies, including VLA models, by jointly learning camera control and manipulation actions~\citep{liu2026sapave} or introducing mechanisms for adaptively selecting task-relevant regions, viewpoints, and observation resolutions~\citep{liu2026activevla}. Other approaches learn task-aware virtual-view exploration policies~\citep{bai2026tvve} or acquire active visual behaviors from human demonstrations~\citep{xiong2025visioninaction}. While these studies primarily focus on integrating active perception into learned manipulation policies, we explore active perception in the emerging paradigm of general-purpose MLLMs as robot policies. In particular, we investigate whether general-purpose MLLMs can leverage their own reasoning capabilities to perform active perception without additional policy training or a dedicated perception policy, and how this capability contributes to robotic manipulation.

\noindent\textbf{Virtual Views and Spatial Reasoning.}
Virtual views have been explored to address the spatial limitations of observations from predefined cameras. RVT leverages observations rendered from 3D scene representations at multiple predefined virtual viewpoints as visual inputs to a manipulation policy~\citep{goyal2023rvt}. VERM further leverages the spatial reasoning capabilities of general-purpose MLLMs to select task-specific virtual viewpoints and provide the resulting observations to a learned manipulation policy~\citep{chen2026verm}. More recently, SpatialHarness extends this line of research to MLLM-based robot policies by introducing an approach that selects virtual viewpoints before task execution and provides observations from these viewpoints together with explicit geometric information throughout manipulation~\citep{wang2026spatialharness}. However, viewpoints selected in advance at the task level cannot adapt to the evolving visual information needs during manipulation. In contrast, we allow the MLLM-based robot policy itself to determine whether and from which viewpoints to acquire additional observations at each decision step. We investigate the effect of policy-directed viewpoint selection on manipulation performance and examine the ability of general-purpose MLLMs to acquire and utilize visual information in response to evolving manipulation contexts.
\begin{figure}[!t]
    \centering
    \includegraphics[width=1\linewidth]{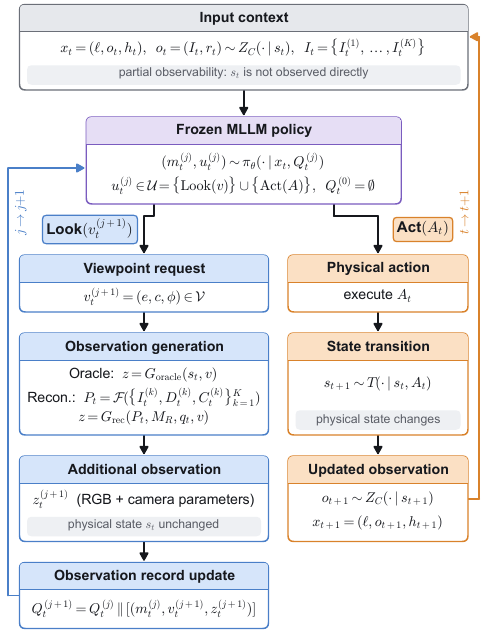}

\caption{
    \textbf{Active perception as a Look--Act decision loop.}
    At each decision step, the frozen MLLM selects either $\operatorname{Look}(v)$ or $\operatorname{Act}(A)$ based on the task instruction, observations, and decision history.
    Look acquires an additional view generated from the complete environment state (oracle) or reconstructed from the existing fixed RGB-D cameras, updating the policy's visual context without changing the physical state.
    Act executes a robot action, changing the environment state and providing feedback for subsequent decisions.
    The same frozen MLLM repeatedly decides whether to observe or act without additional policy training.
}

    \label{fig:decision_loop}
\end{figure}

\section{Active Perception in the MLLM Decision Loop}
\label{sec:active_visual_querying}

In this work, we integrate active perception into the decision-making process of MLLM-based robot policies. Whereas conventional policies determine physical actions based on available observations, we extend the decision space to allow the model itself to determine whether additional observations are needed and from which viewpoints to acquire them.

\subsection{Policy Formulation under Partial Observability}
\label{sec:partially_observable_policy}

We consider sequential robotic manipulation under partial observability, where the underlying physical state of the environment is not directly accessible to the policy. Let $\mathcal S$, $\mathcal A$, and $\mathcal O$ denote the environment state space, physical action space, and observation space, respectively. At each physical decision step $t$, the environment state $s_t\in\mathcal S$ encompasses object poses, robot configurations, and contact states. Rather than directly accessing this state, the policy receives observations from a predefined sensor configuration $\mathcal C$:
\begin{equation}
    o_t\sim Z_{\mathcal C}(\cdot\mid s_t),
    \label{eq:observation_model}
\end{equation}
where $Z_{\mathcal C}$ denotes the observation model associated with the sensor configuration. We consider observations of the form $o_t=(\mathcal I_t,\mathbf r_t)$, where $\mathcal I_t=\{I_t^{(1)},\ldots,I_t^{(K)}\}$ contains visual observations from $K$ predefined cameras, and $\mathbf r_t$ denotes robot state information. The current observation $o_t$, together with the task instruction $\ell$ and the available record of previous observations and decisions $h_t$, constitutes the model's input context:
\begin{equation}
    x_t=(\ell,o_t,h_t).
    \label{eq:decision_context}
\end{equation}

Conditioned on this input context, the MLLM policy generates a physical action along with an accompanying textual note:
\begin{equation}
    (m_t,A_t)\sim\pi_\theta(\cdot\mid x_t),
    \qquad A_t\in\mathcal A,
    \label{eq:direct_policy}
\end{equation}
where $\pi_\theta$ denotes the MLLM policy parameterized by $\theta$, $A_t$ denotes a physical action or action sequence specified through the robot control interface, and $m_t$ describes the model's stated interpretation of the scene or its intended action.

Executing the generated action $A_t$ induces a physical state transition:
\begin{equation}
    s_{t+1}\sim T(\cdot\mid s_t,A_t),
    \label{eq:physical_transition}
\end{equation}
where $T$ denotes the physical state transition model. Following execution, the policy receives updated observations for its subsequent decision.

While this closed-loop decision process allows the policy to adapt its actions to changes in the environment, its visual observations remain determined by the predefined sensor configuration. Consequently, when the available observations do not sufficiently reveal the information needed for a physical decision, the policy cannot directly select additional viewpoints to acquire that information.

\subsection{Active Perception as a Policy Decision}
\label{sec:active_perception_decision}

To address this limitation, we incorporate visual observation acquisition as an operation that the MLLM policy can select. Let $\mathcal V$ denote the set of available viewpoints. The augmented decision space $\mathcal U$ is defined as
\begin{equation}
    \mathcal U={}
    \{\operatorname{Look}(v):v\in\mathcal V\}
    \cup\{\operatorname{Act}(A):A\in\mathcal A\},
    \label{eq:augmented_decision_space}
\end{equation}
where $\operatorname{Look}(v)$ acquires an additional visual observation from the specified viewpoint $v$, and $\operatorname{Act}(A)$ executes a physical action $A$.

Within each physical decision step, the policy may request multiple observations before selecting a physical action. Let $j$ denote the number of observation requests made within physical decision step $t$, and let $\mathcal Q_t^{(j)}$ denote the ordered record of these requests and their corresponding observations, initialized as $\mathcal Q_t^{(0)}=\emptyset$ at the beginning of each step. Conditioned on the base input context $x_t$ and the additional observation record $\mathcal Q_t^{(j)}$, the MLLM generates a textual note and selects its next operation:
\begin{equation}
    (m_t^{(j)},u_t^{(j)})
    \sim\pi_\theta(\cdot\mid x_t,\mathcal Q_t^{(j)}),
    \qquad u_t^{(j)}\in\mathcal U.
    \label{eq:look_act_policy}
\end{equation}

When the model selects $\operatorname{Look}(v_t^{(j+1)})$, it receives an additional observation $z_t^{(j+1)}$ from the requested viewpoint. This observation is appended to the current decision record together with the corresponding viewpoint and textual note:
\begin{equation}
    \begin{aligned}
        \mathcal Q_t^{(j+1)}
        =\mathcal Q_t^{(j)}\mathbin{\Vert}
        \big[
        (m_t^{(j)},v_t^{(j+1)},z_t^{(j+1)})
        \big],
    \end{aligned}
    \label{eq:observation_context_update}
\end{equation}
where $\Vert$ denotes sequence concatenation. In our setting, observation acquisition leaves the underlying physical state $s_t$ unchanged, and the model makes another decision conditioned on the augmented context.

When the model instead selects $\operatorname{Act}(A_t)$, the specified action is executed through the existing robot control interface, inducing a physical state transition as in \cref{eq:physical_transition}. The policy then proceeds to the next physical decision step with the updated input context $x_{t+1}$.

As illustrated in \cref{fig:decision_loop}, this formulation allows the same MLLM to coordinate visual information acquisition and physical actions throughout manipulation by determining both when additional observations are needed and which viewpoints to request.

We instantiate this decision process using general-purpose MLLMs, including GPT-6 Astra and GPT-6 Sol~\citep{openai2026astra}, without additional policy training. In our experiments, the model is allowed to request up to three additional observations within each physical decision step. To evaluate the effect of active perception, we retain the same predefined observations, physical action interface, and protocol for providing previous decision records across policies with and without active perception.

\subsection{Viewpoint-Conditioned Observation Generation}
\label{sec:on_demand_visual_querying}

To implement the observation acquisition operation $\operatorname{Look}(v)$, we parameterize each viewpoint as $v=(\mathbf e,\mathbf c,\phi)$, where $\mathbf e\in\mathbb R^3$ denotes the camera position, $\mathbf c\in\mathbb R^3$ denotes the viewing target, and $\phi$ denotes the vertical field of view. Both the camera position and viewing target are expressed in the robot-root coordinate frame. Rather than selecting from a predefined set of discrete viewpoints, the model can directly specify a viewpoint according to the targets and spatial relationships it seeks to examine.

The visual observation corresponding to a requested viewpoint is generated as
\begin{equation}
    z_t(v)=\mathcal G(\xi_t,v),
    \label{eq:general_view_generation}
\end{equation}
where $\xi_t$ denotes the information available for observation generation, and $\mathcal G$ maps this information and the requested viewpoint to the corresponding visual observation. For each request, the policy receives an RGB image and its associated camera parameters.

To investigate the active perception capabilities of MLLMs while minimizing the effects of imperfect view generation, we first consider oracle views generated from the complete environment state. Since the complete environment state is generally unavailable in real-world settings, we also evaluate whether the benefits of active perception persist when requested views are generated from existing RGB-D measurements.

\noindent\textbf{Oracle Views.}
Oracle views represent an idealized setting in which the complete environment state is available for generating requested observations:
\begin{equation}
    z_t^{\mathrm{oracle}}(v)
    =
    \mathcal G_{\mathrm{oracle}}(s_t,v).
    \label{eq:oracle_view}
\end{equation}
The environment state $s_t$ is used only for observation generation and is not directly accessible to the policy. The model must therefore determine which viewpoint can reveal information relevant to its current decision and infer that information from the acquired visual observation. We instantiate this setting by rendering virtual views from the complete simulator state.

\noindent\textbf{Reconstructed Views.}
To generate requested observations without access to the complete environment state, we construct a colored point cloud from the RGB-D measurements of the existing cameras:
\begin{equation}
    \mathcal P_t
    =
    \mathcal F\left(
        \{I_t^{(k)},D_t^{(k)},C_t^{(k)}\}_{k=1}^{K}
    \right),
    \label{eq:point_cloud_reconstruction}
\end{equation}
where $I_t^{(k)}$ and $D_t^{(k)}$ denote the RGB and depth measurements of the $k$-th camera, respectively, $C_t^{(k)}$ denotes its calibration parameters, and $\mathcal F$ back-projects and fuses the measurements into a common coordinate frame. The robot is excluded from the point cloud reconstruction and represented separately using its known geometric model.

The requested observation is generated by combining the reconstructed scene with the robot's geometric model:
\begin{equation}
    z_t^{\mathrm{rec}}(v)
    =
    \mathcal G_{\mathrm{rec}}
    (\mathcal P_t,\mathcal M_R,\mathbf q_t,v),
    \label{eq:reconstruction_view}
\end{equation}
where $\mathcal M_R$ denotes the robot's geometric model, $\mathbf q_t$ denotes its current joint configuration, and $\mathcal G_{\mathrm{rec}}$ generates the observation corresponding to the requested viewpoint. The robot geometry is posed according to $\mathbf q_t$ and composited with the reconstructed scene based on their relative depths.

Although reconstructed views are constrained by the scene geometry captured by the existing sensors, they allow the policy to observe the scene from viewpoints beyond those of the original cameras. The model is informed that black regions in reconstructed views correspond to areas not captured by the original cameras.

The resulting decision structure allows us to trace the model's stated observation intentions, requested viewpoints, acquired visual evidence, and subsequent physical actions. This provides a basis for analyzing how the model acquires and utilizes visual information, as well as where limitations arise along the process from information acquisition to physical action execution.
\section{Evaluating Active Perception}
\label{sec:evaluation}

\begin{table*}[t]
\centering
\caption{
\textbf{Manipulation performance on selected RoboLab tasks.}
Results are reported as success rate / task score (\%), with single values indicating success rate only.
$T$ denotes the episode time limit (s).
Results marked with $\dagger$ are obtained from Astranomy~\citep{yang2026astranomy} for the corresponding tasks.
Active Views (Oracle) uses simulator-rendered views, whereas Active Views (Recon.) uses views generated from RGB-D reconstructions.
Best nonzero success rates and task scores are independently highlighted in bold, including ties.
}
\label{tab:tasks}

\small
\setlength{\tabcolsep}{3pt}
\renewcommand{\arraystretch}{1.12}

\resizebox{\textwidth}{!}{%
\begin{tabular}{@{}lrcccccccccc@{}}
\toprule
& & \multicolumn{2}{c}{Robot Foundation Models$^{\dagger}$}
& \multicolumn{8}{c}{GPT-6 Astra} \\
\cmidrule(lr){3-4}
\cmidrule(lr){5-12}
Task
& $T$ (s)
& Cosmos3
& $\pi_{0.5}$
& \shortstack{Direct\\EEF$^{\dagger}$}
& \shortstack{Direct\\Joint$^{\dagger}$}
& \shortstack{Direct\\B-spline$^{\dagger}$}
& Agentic$^{\dagger}$
& Orchestrated$^{\dagger}$
& \shortstack{Default\\Views}
& \shortstack{Active Views\\(Oracle)}
& \shortstack{Active Views\\(Recon.)} \\
\midrule

BagelsOnPlate
& 60
& 0 & 0
& 0 & 0 & 0
& 0\,/\,20
& 0\,/\,30
& 0\,/\,\textbf{40}
& \textbf{20}\,/\,30
& 0\,/\,\textbf{40} \\

CoffeePotInBin
& 60
& 10 & 0
& 0 & 0 & 0
& 40\,/\,40
& 0\,/\,0
& 0\,/\,0
& 80\,/\,80
& \textbf{100}\,/\,\textbf{100} \\

PickDrill
& 40
& 0 & 0
& 0 & 0 & 0
& 0\,/\,0
& 0\,/\,\textbf{100}
& 0\,/\,\textbf{100}
& 20\,/\,\textbf{100}
& \textbf{40}\,/\,\textbf{100} \\

RecycleCartonsOnBox
& 90
& 0 & 0
& 0 & 0 & 0
& 0\,/\,0
& 0\,/\,70
& 0\,/\,40
& 0\,/\,\textbf{100}
& 0\,/\,90 \\

ReorientAllMugs
& 90
& 0 & 0
& 0 & \textbf{20} & 0
& \textbf{20}\,/\,\textbf{60}
& 0\,/\,56.7
& 0\,/\,50
& 0\,/\,50
& \textbf{20}\,/\,37 \\

ToolsPickingDrill
& 60
& 0 & 0
& 0 & 0 & 0
& 0\,/\,0
& 0\,/\,0
& 0\,/\,0
& \textbf{40}\,/\,\textbf{40}
& 20\,/\,20 \\

ToolsPickingHammer
& 60
& 20 & 0
& 20 & 20 & 0
& 40\,/\,\textbf{80}
& 20\,/\,40
& 20\,/\,40
& \textbf{60}\,/\,60
& 20\,/\,\textbf{80} \\

UtensilsInMug
& 90
& 0 & 0
& 20 & 20 & 0
& 40\,/\,80
& 20\,/\,40
& 0\,/\,50
& \textbf{100}\,/\,\textbf{100}
& \textbf{100}\,/\,\textbf{100} \\

FoodPacking1Boxes
& 60
& 0 & 0
& 60 & 0 & 40
& \textbf{100}\,/\,\textbf{100}
& \textbf{100}\,/\,\textbf{100}
& 80\,/\,80
& 80\,/\,80
& 80\,/\,80 \\

KeyboardOutOfBin
& 60
& 70 & 20
& 0 & 0 & 0
& 60\,/\,60
& 20\,/\,20
& 40\,/\,40
& \textbf{100}\,/\,\textbf{100}
& 80\,/\,80 \\

LargerObjectRaisinBoxInBin
& 30
& 0 & 10
& 40 & 20 & 0
& \textbf{100}\,/\,\textbf{100}
& 40\,/\,40
& 80\,/\,80
& \textbf{100}\,/\,\textbf{100}
& \textbf{100}\,/\,\textbf{100} \\

MoveBananaToBagelPlate
& 90
& 0 & 0
& 40 & 0 & 40
& \textbf{100}\,/\,\textbf{100}
& \textbf{100}\,/\,\textbf{100}
& 60\,/\,90
& 60\,/\,80
& 40\,/\,60 \\

PickUpGreenObject
& 30
& 0 & 0
& 20 & 0 & 0
& \textbf{80}\,/\,\textbf{90}
& 0\,/\,50
& 0\,/\,50
& 60\,/\,80
& \textbf{80}\,/\,\textbf{90} \\

RecycleCartonsVerticalCrate
& 90
& 0 & 0
& 0 & 0 & 0
& \textbf{80}\,/\,\textbf{100}
& 40\,/\,70
& 20\,/\,40
& \textbf{80}\,/\,\textbf{100}
& 0\,/\,20 \\

ReorientRedMug
& 60
& 40 & 70
& 60 & 20 & 0
& \textbf{100}\,/\,\textbf{100}
& 60\,/\,80
& 60\,/\,70
& 80\,/\,90
& 60\,/\,80 \\

ReorientWhiteMugs
& 60
& 20 & 80
& 20 & 0 & 40
& \textbf{100}\,/\,\textbf{100}
& 80\,/\,90
& 20\,/\,40
& 0\,/\,40
& 20\,/\,50 \\

WhiteMugInCenterOfTable
& 30
& 50 & 80
& 20 & 40 & 0
& \textbf{100}\,/\,\textbf{100}
& 40\,/\,86.7
& 0\,/\,66.7
& 80\,/\,93.3
& 80\,/\,\textbf{100} \\

\midrule
\textbf{Average}
& 
& 12.4 & 15.3
& 17.6 & 8.2 & 7.1
& \textbf{56.5}\,/\,66.5
& 30.6\,/\,57.3
& 22.4\,/\,51.6
& \textbf{56.5}\,/\,\textbf{77.8}
& 49.4\,/\,72.2 \\
\bottomrule

\end{tabular}%
}
\end{table*}
\begin{table}[t]
    \centering
    \caption{\textbf{Manipulation performance on Ditto-Bench Hard.}
    We evaluate GPT-6 Astra with and without active perception
    over ten episodes per task.
    Active Views uses oracle views.
    SR denotes task success rate (\%), and Peak denotes mean peak task progress.}
    \label{tab:ditto_main}
    \small
    \setlength{\tabcolsep}{3pt}
    \renewcommand{\arraystretch}{1.08}
    \begin{tabular*}{\columnwidth}{@{\extracolsep{\fill}}lrrrr@{}}
        \toprule
        & \multicolumn{2}{c}{Default Views}
        & \multicolumn{2}{c}{Active Views} \\
        \cmidrule(lr){2-3}
        \cmidrule(lr){4-5}
        Task & SR$\uparrow$ & Peak$\uparrow$
             & SR$\uparrow$ & Peak$\uparrow$ \\
        \midrule
        Slanted board
            & 90 & 0.92 & \textbf{100} & \textbf{1.00} \\
        Odd geometry
            & 70 & 0.93 & \textbf{100} & \textbf{1.00} \\
        Precision insert
            & 0 & 0.05 & \textbf{70} & \textbf{0.80} \\
        Stand object
            & 0 & 0.17 & 0 & \textbf{0.21} \\
        Tool drawer
            & 0 & 0.00 & \textbf{20} & \textbf{0.36} \\
        Unlock ring
            & 0 & 0.57 & \textbf{20} & \textbf{0.60} \\
        \midrule
        \textbf{Average}
            & 26.7 & 0.44 & \textbf{51.7} & \textbf{0.66} \\
        \bottomrule
    \end{tabular*}
\end{table}
\begin{table}[t]
\centering
\caption{
\textbf{Manipulation performance with GPT-6 Sol on RoboLab.}
Results are reported as success rate / task score (\%) on the same 17 tasks as in \cref{tab:tasks}, with five episodes per task.
We follow the experimental protocol used for the corresponding GPT-6 Astra configurations.
Best nonzero success rates and task scores are independently highlighted in bold, including ties.
}
\label{tab:robolab_sol}

\small
\setlength{\tabcolsep}{3pt}
\renewcommand{\arraystretch}{1.12}

\resizebox{\columnwidth}{!}{%
\begin{tabular}{@{}lccc@{}}
\toprule
Task
& \shortstack{Default\\Views}
& \shortstack{Active Views\\(Oracle)}
& \shortstack{Active Views\\(Recon.)} \\
\midrule

BagelsOnPlate
& 0\,/\,\textbf{20}
& 0\,/\,\textbf{20}
& 0\,/\,\textbf{20} \\

CoffeePotInBin
& 0\,/\,0
& \textbf{20}\,/\,\textbf{20}
& 0\,/\,0 \\

PickDrill
& 0\,/\,\textbf{100}
& 0\,/\,\textbf{100}
& 0\,/\,\textbf{100} \\

RecycleCartonsOnBox
& 0\,/\,0
& 0\,/\,\textbf{30}
& 0\,/\,\textbf{30} \\

ReorientAllMugs
& \textbf{20}\,/\,50
& \textbf{20}\,/\,\textbf{66.7}
& \textbf{20}\,/\,46.7 \\

ToolsPickingDrill
& 0\,/\,0
& 0\,/\,0
& 0\,/\,0 \\

ToolsPickingHammer
& 20\,/\,40
& \textbf{100}\,/\,\textbf{100}
& 60\,/\,\textbf{100} \\

UtensilsInMug
& 0\,/\,40
& 40\,/\,\textbf{70}
& \textbf{60}\,/\,\textbf{70} \\

FoodPacking1Boxes
& 20\,/\,20
& \textbf{80}\,/\,\textbf{80}
& 40\,/\,40 \\

KeyboardOutOfBin
& 0\,/\,0
& \textbf{20}\,/\,\textbf{20}
& 0\,/\,\textbf{20} \\

LargerObjectRaisinBoxInBin
& 60\,/\,60
& \textbf{80}\,/\,\textbf{80}
& \textbf{80}\,/\,\textbf{80} \\

MoveBananaToBagelPlate
& \textbf{60}\,/\,\textbf{90}
& 40\,/\,60
& 40\,/\,60 \\

PickUpGreenObject
& 0\,/\,\textbf{50}
& 0\,/\,\textbf{50}
& 0\,/\,\textbf{50} \\

RecycleCartonsVerticalCrate
& 0\,/\,0
& \textbf{60}\,/\,\textbf{80}
& 0\,/\,20 \\

ReorientRedMug
& 20\,/\,30
& \textbf{80}\,/\,\textbf{90}
& 40\,/\,50 \\

ReorientWhiteMugs
& \textbf{60}\,/\,60
& \textbf{60}\,/\,\textbf{80}
& \textbf{60}\,/\,\textbf{80} \\

WhiteMugInCenterOfTable
& 20\,/\,73.3
& 0\,/\,73.3
& \textbf{40}\,/\,\textbf{80} \\

\midrule
\textbf{Average}
& 16.5\,/\,37.3
& \textbf{35.3}\,/\,\textbf{60.0}
& 25.9\,/\,49.8 \\
\bottomrule
\end{tabular}%
}
\end{table}
We evaluate the effects of active perception on the manipulation performance and cost of MLLM-based robot policies. We further examine the role of policy-directed viewpoint selection through comparisons with alternative viewpoint strategies and investigate whether the benefits of active perception persist when requested observations are generated from existing RGB-D measurements.

\subsection{Experimental Setup}
\label{sec:experimental_setup}

\noindent\textbf{Benchmarks.}
We evaluate active perception on two robotic manipulation benchmarks, RoboLab~\citep{yang2026robolab} and Ditto-Bench~\citep{long2026astra}, which feature different robot configurations and action interfaces. RoboLab encompasses diverse everyday manipulation tasks involving grasping, transportation, alignment, and placement, and provides RGB observations from two over-shoulder cameras and a wrist camera. We evaluate 17 selected tasks that highlight the manipulation limitations of existing GPT-6 Astra-based robot policies~\citep{yang2026astranomy}. Ditto-Bench focuses on physical interactions involving geometric constraints and contact, and provides RGB observations from an external camera and a wrist camera. We evaluate all six tasks in the Hard difficulty category, which require precise spatial reasoning and physical control. Detailed task selection criteria and evaluation protocols are provided in \cref{supp:tasks}.

\noindent\textbf{Policy Configurations.}
We evaluate the MLLM-based robot policy formulated in \cref{sec:active_visual_querying} under two observation settings: \emph{Default Views}, which relies on observations from predefined cameras, and \emph{Active Views}, which additionally allows the model to acquire observations from viewpoints of its choice. Depending on the observation generation mechanism, we distinguish between \emph{Active Views (Oracle)} and \emph{Active Views (Recon.)}, using oracle views unless otherwise specified. Following prior evaluations, the policy generates sequences of absolute end-effector poses and gripper commands on RoboLab~\citep{yang2026astranomy}, and relative end-effector pose changes with gripper commands on Ditto-Bench~\citep{long2026astra}. Within each benchmark, both settings share the same underlying MLLM, default observations, physical action interface, protocol for providing previous decision records, and initial environment configurations. Our primary experiments use GPT-6 Astra, complemented by an additional evaluation with GPT-6 Sol on the same RoboLab tasks. Further implementation and inference details are provided in \Cref{supp:setup}.

\noindent\textbf{Evaluation Metrics.}
Following prior evaluations~\citep{yang2026astranomy,long2026astra}, we report task success rate (SR), along with task scores for RoboLab and peak task progress achieved within each episode for Ditto-Bench. We additionally report API costs and the number of physical control steps to characterize inference cost and physical execution length.

\begin{table}[!t]
\centering
\caption{
\textbf{Inference cost and physical execution length.}
SR denotes task success rate (\%).
\$/Ep.\ and Steps denote the mean API cost and number of control steps per episode, respectively, computed over all or only successful episodes as indicated.
\$/Succ.\ denotes the total API cost of all episodes divided by the number of successful episodes.
Parenthesized values denote task-level averages, computed by first averaging over successful episodes within each task and then across tasks with at least one success.
Results marked with $\dagger$ are obtained from Astranomy~\citep{yang2026astranomy} for the corresponding RoboLab tasks, for which only task-level statistics of successful episodes are available.
Control frequencies are 15\,Hz for RoboLab and 30\,Hz for Ditto-Bench.
}
\label{tab:cost_length}

\small
\setlength{\tabcolsep}{2pt}
\renewcommand{\arraystretch}{1.12}

\resizebox{\columnwidth}{!}{%
\begin{tabular}{@{}lrrrrrr@{}}
\toprule
& & \multicolumn{3}{c}{All Episodes}
& \multicolumn{2}{c}{Successful Episodes} \\
\cmidrule(lr){3-5}
\cmidrule(lr){6-7}
Policy
& SR$\uparrow$
& \$/Ep.$\downarrow$
& \$/Succ.$\downarrow$
& Steps$\downarrow$
& \$/Ep.$\downarrow$
& Steps$\downarrow$ \\
\midrule

\multicolumn{7}{@{}l}{\textit{RoboLab --- GPT-6 Astra}} \\
\addlinespace[2pt]

Direct EEF$^{\dagger}$
& 17.6
& \multicolumn{3}{c}{\multirow{3}{*}{\textit{Not reported}}}
& (2.85) & (408) \\

Agentic$^{\dagger}$
& \textbf{56.5}
& \multicolumn{3}{c}{}
& (34.91) & (516) \\

Orchestrated$^{\dagger}$
& 30.6
& \multicolumn{3}{c}{}
& (22.34) & (582) \\

\addlinespace[3pt]

Default Views
& 22.4
& 5.97 & 26.71 & 797
& \textbf{1.83} (2.35)
& 279 (337) \\

Active Views (Oracle)
& \textbf{56.5}
& \textbf{5.15} & \textbf{9.12} & \textbf{581}
& 2.17 (\textbf{2.32})
& 267 (\textbf{292}) \\

Active Views (Recon.)
& 49.4
& 5.79 & 11.71 & 643
& 1.98 (2.59)
& \textbf{241} (301) \\

\midrule

\multicolumn{7}{@{}l}{\textit{RoboLab --- GPT-6 Sol}} \\
\addlinespace[2pt]

Default Views
& 16.5
& \textbf{1.85} & 11.21 & 882
& 1.19 & 577 \\

Active Views (Oracle)
& \textbf{35.3}
& 2.22 & \textbf{6.29} & \textbf{753}
& 1.25 & 443 \\

Active Views (Recon.)
& 25.9
& 2.17 & 8.39 & 787
& \textbf{0.87} & \textbf{326} \\

\midrule

\multicolumn{7}{@{}l}{\textit{Ditto-Bench Hard --- GPT-6 Astra}} \\
\addlinespace[2pt]

Default Views
& 26.7
& \textbf{7.60} & 28.48 & 376
& \textbf{4.87} & 258 \\

Active Views (Oracle)
& \textbf{51.7}
& 8.12 & \textbf{15.72} & \textbf{321}
& 5.72 & \textbf{243} \\

\bottomrule
\end{tabular}%
}
\end{table}
\begin{table}[!t]
\centering
\caption{
\textbf{Comparison of viewpoint selection strategies on RoboLab.}
Results are averaged over eight tasks with five episodes per task and policy.
SR and Score denote task success rate (\%) and task score (\%), respectively.
\$/Ep.\ denotes the mean API cost per episode, including the pre-execution viewpoint selection cost for Preselected Views.
Additional Views/Dec.\ denotes the average number of additional visual observations per physical decision, excluding observations from the predefined cameras.
}
\label{tab:view_strategy_comparison}

\small
\setlength{\tabcolsep}{3pt}
\renewcommand{\arraystretch}{1.12}

\resizebox{\columnwidth}{!}{%
\begin{tabular}{@{}lrrrr@{}}
\toprule
Policy
& SR$\uparrow$
& Score$\uparrow$
& \$/Ep.$\downarrow$
& \shortstack{Additional\\Views/Dec.} \\
\midrule

Default Views
& 10.0 & 35.8 & 6.27 & 0 \\

Gripper-Following Views
& 35.0 & 55.4 & 5.72 & 2 \\

Preselected Views
& 27.5 & 50.4 & 7.60 & 2 \\

\midrule

Active Views (Oracle)
& \textbf{65.0} & 74.2 & \textbf{4.20} & 0.96 \\

Active Views (Recon.)
& 62.5 & \textbf{77.5} & 4.21 & 0.64 \\

\bottomrule
\end{tabular}%
}
\end{table}
\begin{table}[!t]
\centering
\caption{
\textbf{Manipulation performance with oracle and reconstructed observations.}
Results are averaged over 17 RoboLab tasks with five episodes per task and policy.
SR and Score denote task success rate (\%) and task score (\%), respectively.
Active Views (Oracle) uses observations rendered from the complete simulator state, whereas Active Views (Recon.) uses observations reconstructed from the predefined RGB-D camera measurements.
}
\label{tab:oracle_reconstruction}

\small
\setlength{\tabcolsep}{3pt}
\renewcommand{\arraystretch}{1.12}

\begin{tabular*}{\columnwidth}{@{\extracolsep{\fill}}lrrrr@{}}
\toprule
& \multicolumn{2}{c}{GPT-6 Astra}
& \multicolumn{2}{c}{GPT-6 Sol} \\
\cmidrule(lr){2-3}
\cmidrule(lr){4-5}

Policy
& SR$\uparrow$ & Score$\uparrow$
& SR$\uparrow$ & Score$\uparrow$ \\
\midrule

Default Views
& 22.4 & 51.6
& 16.5 & 37.3 \\

Active Views (Oracle)
& \textbf{56.5} & \textbf{77.8}
& \textbf{35.3} & \textbf{60.0} \\

Active Views (Recon.)
& 49.4 & 72.2
& 25.9 & 49.8 \\

\bottomrule
\end{tabular*}
\end{table}

\subsection{Effect on Manipulation Performance and Cost}
\label{sec:manipulation_performance}

\noindent\textbf{Manipulation Performance.}
As shown in \cref{tab:tasks}, active perception improves the success rate of GPT-6 Astra on RoboLab from 22.4\% to 56.5\% and the average task score from 51.6\% to 77.8\%. Success rates improve on 12 of the 17 tasks. Notably, Active Views achieves success rates of 100\% and 80\% on \textit{UtensilsInMug} and \textit{CoffeePotInBin}, respectively, whereas Default Views fails in all evaluated episodes of both tasks. Similar improvements are observed on Ditto-Bench Hard (\cref{tab:ditto_main}), where the success rate increases from 26.7\% to 51.7\% and the mean peak task progress from 0.44 to 0.66. In particular, the success rate on \textit{Precision Insert}, which requires precise spatial alignment, increases from 0\% to 70\%. Our additional evaluation with GPT-6 Sol also shows an improvement in success rate from 16.5\% to 35.3\% on RoboLab (\cref{tab:robolab_sol}). These results demonstrate that active perception improves manipulation performance across different robot configurations, action interfaces, and MLLMs, enabling the policy to successfully perform tasks on which it previously failed.

\noindent\textbf{Inference Cost and Execution Length.}
Although active perception incurs additional model calls, better-informed action decisions may reduce unnecessary physical actions and repeated manipulation attempts. As shown in \cref{tab:cost_length}, Active Views reduces the average number of physical control steps across all three evaluation settings, with the same trend observed for successful episodes. While the average API cost per episode either decreases or increases moderately depending on the setting, the API cost per success, defined as the total API cost divided by the number of successful episodes, decreases across all settings. Thus, despite the additional model calls, active perception enables more successful task executions for a given API budget. Notably, on the selected RoboLab tasks, Active Views matches the success rate of the previously reported Agentic policy (56.5\%) while achieving a higher average task score (77.8\% vs.\ 66.5\%). Using the same task-level aggregation of successful episodes, Active Views incurs approximately one-fifteenth of the API cost of Agentic (\$2.32 vs.\ \$34.91) and requires fewer physical control steps (292 vs.\ 516). These results suggest that active perception can achieve manipulation performance comparable to that of an agentic policy at substantially lower inference cost, without relying on an elaborate agentic architecture.


\subsection{The Role of Policy-Directed Viewpoint Selection}
\label{sec:viewpoint_selection}

To investigate whether the observed performance gains arise simply from providing additional visual information or from allowing the policy to determine viewpoints during manipulation, we compare Active Views with two alternative viewpoint strategies. Both strategies provide two additional virtual camera observations alongside the three predefined RoboLab camera observations at every physical decision.

\noindent\textbf{Alternative Viewpoint Strategies.}
\begin{itemize}
    \item \textbf{Gripper-Following Views.} Two virtual camera viewpoints are automatically updated according to the current gripper pose, providing observations of the gripper fingers and the space between them from different directions to reveal gripper--object relationships.
    \item \textbf{Preselected Views.} Following the viewpoint selection approach of \citet{wang2026spatialharness}, the MLLM identifies spatial relationships relevant to task completion based on the task objective and initial observations, and selects two viewpoints to observe these relationships. The selected viewpoints remain fixed throughout manipulation, while observations from these viewpoints are updated at every physical decision. We use a higher reasoning effort (\texttt{xhigh}) for pre-execution viewpoint selection.
\end{itemize}
All configurations use GPT-6 Astra with the same reasoning effort for physical decisions, default observations, and physical action interface. We evaluate these configurations on eight selected RoboLab tasks. Further implementation details are provided in \Cref{supp:view_controls}.

\noindent\textbf{Comparison.}
As shown in \cref{tab:view_strategy_comparison}, Gripper-Following Views and Preselected Views improve the success rate over Default Views from 10.0\% to 35.0\% and 27.5\%, respectively, demonstrating the benefits of additional observations that complement the default views. Active Views, however, substantially outperforms both strategies, achieving a success rate of 65.0\%. As the physical state and intended actions evolve throughout manipulation, so does the visual information required for decision-making. Active Views allows the policy to select viewpoints appropriate to each decision in response to these evolving information needs. Moreover, while both alternative strategies provide two additional observations at every physical decision, Active Views requests an average of only 0.96 additional observations and incurs a lower average API cost per episode (\$4.20 compared with \$5.72 and \$7.60 for Gripper-Following Views and Preselected Views, respectively). These results highlight the importance of not only providing additional visual information but also allowing the policy to selectively acquire observations according to its evolving information needs.


\subsection{Beyond Oracle Observations}
\label{sec:beyond_oracle}

The oracle observations used in our preceding experiments are generated from the complete simulator state. Since the complete environment state is generally unavailable in real-world settings, we investigate whether the benefits of active perception persist when requested observations are generated from RGB-D-based scene reconstructions, as described in \cref{sec:on_demand_visual_querying}.

\noindent\textbf{Manipulation Performance with Reconstructed Observations.}
As shown in \cref{tab:oracle_reconstruction}, Active Views (Recon.) with GPT-6 Astra achieves a success rate of 49.4\% and an average task score of 72.2\% on RoboLab. Although lower than those achieved with oracle observations (56.5\% and 77.8\%, respectively), these results retain much of the improvement over Default Views (22.4\% and 51.6\%, respectively). A similar trend is observed with GPT-6 Sol, where reconstructed observations improve the success rate from 16.5\% to 25.9\%. These results demonstrate that the benefits of active perception can largely persist when requested observations are generated from existing RGB-D measurements without access to the complete environment state.

\noindent\textbf{Qualitative Analysis.}
\Cref{fig:supp_recon_cases} compares oracle and reconstructed observations generated from identical viewpoints requested by the model during manipulation. Despite incomplete representations of object shapes and surfaces, reconstructed observations can complement existing views by revealing spatial relationships relevant to the current decision. This suggests that useful visual evidence can be acquired through active perception even without complete scene reconstruction. Nevertheless, the loss of task-relevant geometric information may affect subsequent action decisions. For example, on \textit{RecycleCartonsVerticalCrate}, incomplete surface reconstruction obscures the distinction between the side opening and the closed top of the container, leading to an incorrect placement decision in the failure case shown in \cref{fig:supp_failure_recon}.

\begin{figure*}[!t]
    \centering
    \includegraphics[width=\textwidth]{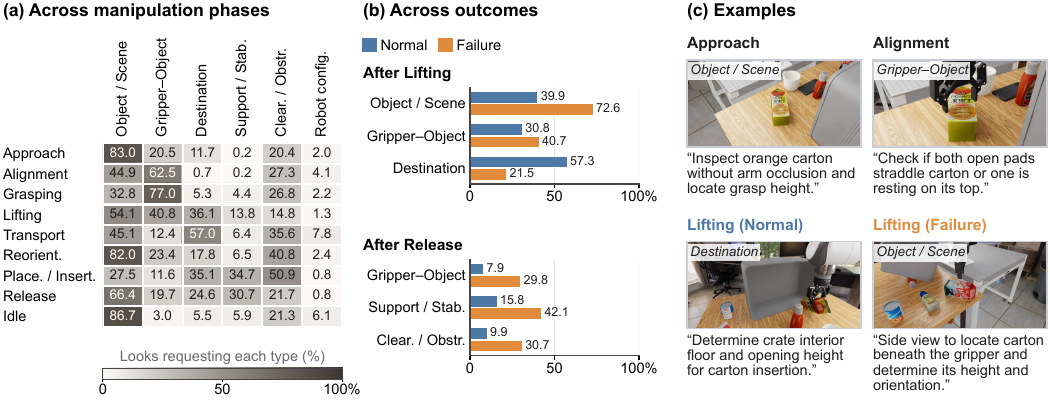}
    \caption{
    \textbf{Context-dependent visual information seeking.}
    \textbf{(a)} Proportion of Look requests containing each information
    type, grouped by the preceding manipulation phase.
    Initial decisions are grouped with Approach.
    \textbf{(b)} Comparison of selected information types following
    normal and failed executions of lifting and release actions.
    \textbf{(c)} Representative examples of visual information seeking
    across manipulation phases and execution outcomes, showing the
    selected views, information types, and associated Look notes.
    Each Look request may contain multiple information types;
    percentages therefore need not sum to 100\%.
    The information sought by the policy varies with both the
    manipulation phase and the outcome of the preceding physical action.
    }
    \label{fig:context_dependent_information}
\end{figure*}

\begin{figure*}[t]
    \centering
    \includegraphics[width=\textwidth]{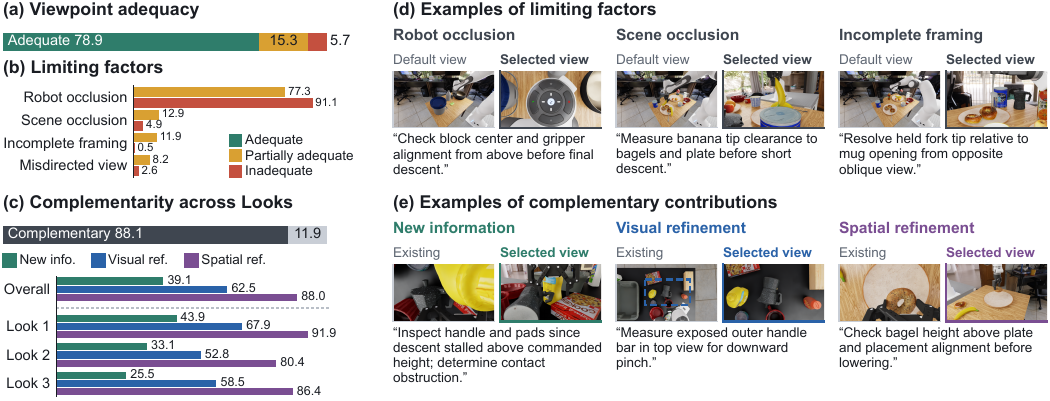}
\caption{
    \textbf{Effectiveness of viewpoint selection.}
    (a) Adequacy of selected viewpoints with respect to their intended observation purposes.
    (b) Limiting factors in partially adequate and inadequate views.
    (c) Types of complementary visual contributions overall and across successive \texttt{Look} requests.
    (d, e) Qualitative examples of limiting factors and complementary contributions, respectively, shown alongside reference observations and their associated \texttt{Look} notes.
    Multiple limiting factors and contribution types may apply to a single view.
}
\label{fig:viewpoint_selection}
\end{figure*}

\section{Understanding Visual Information Acquisition}
\label{sec:understanding}

\subsection{Context-Dependent Information Seeking}
\label{sec:context_dependent_information}

\begin{figure}[!t]
    \centering
    \includegraphics[width=\columnwidth]{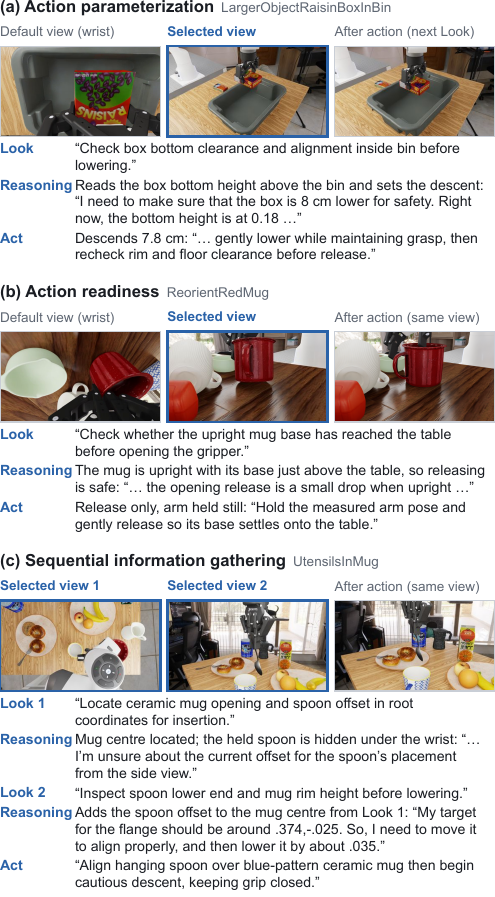}
    \caption{
        From acquired visual information to action decisions.
        (a) Action parameterization: the policy estimates the
        height of the box and determines the required downward
        displacement.
        (b) Action readiness: the policy assesses the spatial
        relationship between the mug and the supporting surface
        before releasing the gripper.
        (c) Sequential information gathering: the policy
        identifies unresolved information needs and integrates
        complementary observations to determine the subsequent
        physical action.
        Each example presents the observation purpose, excerpts
        from the reasoning summaries, and the subsequent action.
    }
    \label{fig:info_to_action}
\end{figure}

We investigate what visual information the model seeks during manipulation and how its information needs vary across manipulation contexts. To this end, we analyze the observation purposes expressed by the model in 6,696 \texttt{Look} requests collected on RoboLab. We categorize the requested information into six types: object and scene properties, gripper--object relationships, destination, support and stability, clearance and obstruction, and robot configuration. Each request may involve multiple information types and is analyzed in relation to the manipulation phase and execution outcome of the preceding physical action. Detailed definitions and annotation protocols are provided in the supplementary material.

\noindent\textbf{Information Seeking across Manipulation Phases.}
As shown in \Cref{fig:context_dependent_information}(a), the visual information sought by the model varies across manipulation phases. While 83.0\% of \texttt{Look} requests associated with Approach concern object and scene properties, 62.5\% and 77.0\% of requests following Alignment and Grasping, respectively, concern gripper--object relationships. Following Transport, destination-related information is requested most frequently (57.0\%), whereas clearance and obstruction become prominent following Placement and Insertion (50.9\%). The examples in \Cref{fig:context_dependent_information}(c) illustrate this context dependence: the model seeks to inspect the orange carton during Approach and examines the alignment between the gripper pads and the carton following Alignment. These results indicate that the model seeks information about different spatial and physical relationships as manipulation progresses, rather than simply maintaining its visual attention on the manipulated object.

\begin{figure}[!t]
    \centering
    \includegraphics[width=\columnwidth]{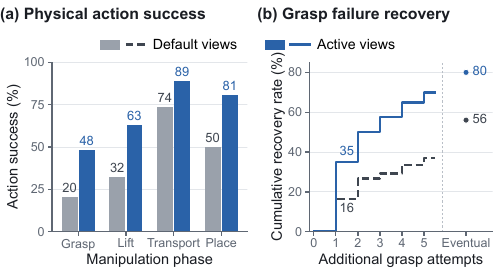}
    \caption{
        Physical action outcomes with and without active perception.
        (a) Task-averaged action success rates across four manipulation
        phases, including only tasks with at least three actions in the
        corresponding phase under both observation settings.
        (b) Cumulative recovery rate following a failed grasp as a
        function of the number of additional grasp attempts.
        \textit{Eventual} denotes recovery by the end of the episode,
        regardless of the number of additional attempts.
    }
    \label{fig:physical_action_outcomes}
\end{figure}

\noindent\textbf{Information Seeking in Response to Execution Outcomes.}
Even within the same manipulation phase, the information sought by the model varies with the outcome of the preceding action. As shown in \Cref{fig:context_dependent_information}(b), following normally executed lifting actions, 57.3\% of \texttt{Look} requests concern destination-related information. Following failed lifting actions, this proportion decreases to 21.5\%, while requests concerning object and scene properties increase from 39.9\% to 72.6\%. As illustrated in \Cref{fig:context_dependent_information}(c), the model requests a view to examine the crate opening following a successful lift, whereas it seeks to reassess the position and orientation of the carton following a failed lift. This suggests a shift from gathering information for subsequent manipulation when execution proceeds as intended to reassessing the current object and scene state following a failure. Similar variations are observed following Release, where requests concerning support and stability increase from 15.8\% following normal execution to 42.1\% following failed execution.

Together, these results indicate that the visual information sought by the model depends not only on the task objective but also on the progress of manipulation and the outcomes of preceding physical actions.

\subsection{Effectiveness of Viewpoint Selection}
\label{sec:viewpoint_selection_effectiveness}

\noindent\textbf{Viewpoint Adequacy.}
We evaluate how effectively the model selects viewpoints to expose its intended observation targets. The adequacy of each selected view is assessed based on the visibility of the key objects and regions specified in the model's observation purpose. Across all \texttt{Look} requests, 78.9\% of the selected views are classified as adequate, while 15.3\% and 5.7\% are classified as partially adequate and inadequate, respectively (\Cref{fig:viewpoint_selection}(a)). These results indicate that MLLM-based robot policies can generally select viewpoints that reveal the targets relevant to their observation purposes.

\noindent\textbf{Limitations of Viewpoint Selection.}
Among partially adequate and inadequate views, occlusion by the robot itself is the predominant limiting factor, occurring in 81.1\% of these views (\Cref{fig:viewpoint_selection}(b)). Even when the policy can freely specify viewpoints, the physical structure of the robot remains a major constraint on visual information acquisition (\Cref{fig:viewpoint_selection}(d)). Effective viewpoint selection therefore requires consideration of not only the locations of observation targets but also their geometric relationships with the robot.

\noindent\textbf{Complementarity of Selected Views.}
Beyond exposing the intended observation targets, additional views should complement the observations already available to the policy. We assess whether each \texttt{Look} provides useful additional visual cues relevant to its observation purpose, relative to the default camera observations and any preceding \texttt{Look} observations within the same physical decision step. Overall, 88.1\% of the selected views are classified as complementary, with this proportion reaching 98.8\% among adequate views. Conversely, 92.1\% of non-complementary views are classified as partially adequate or inadequate (\Cref{fig:viewpoint_selection}(c)).

To characterize how additional views complement existing observations, we identify three types of visual contribution: \textit{new information}, \textit{visual refinement}, and \textit{spatial refinement} (\Cref{fig:viewpoint_selection}(e)), which occur in 39.1\%, 62.5\%, and 88.0\% of all \texttt{Look} requests, respectively. Across successive observation requests, the proportion of views revealing previously unseen information decreases from 43.9\% in the first \texttt{Look} to 25.5\% in the third. Nevertheless, 58.5\% of third \texttt{Look} requests provide finer visual details of previously observed information, and 86.4\% provide additional spatial cues (\Cref{fig:viewpoint_selection}(c)). These findings suggest that sequential active perception serves not only to uncover previously unseen information but also to refine manipulation-relevant information by accumulating visual evidence from multiple viewpoints.

\begin{figure*}[!t]
    \centering
    \includegraphics[width=\textwidth]{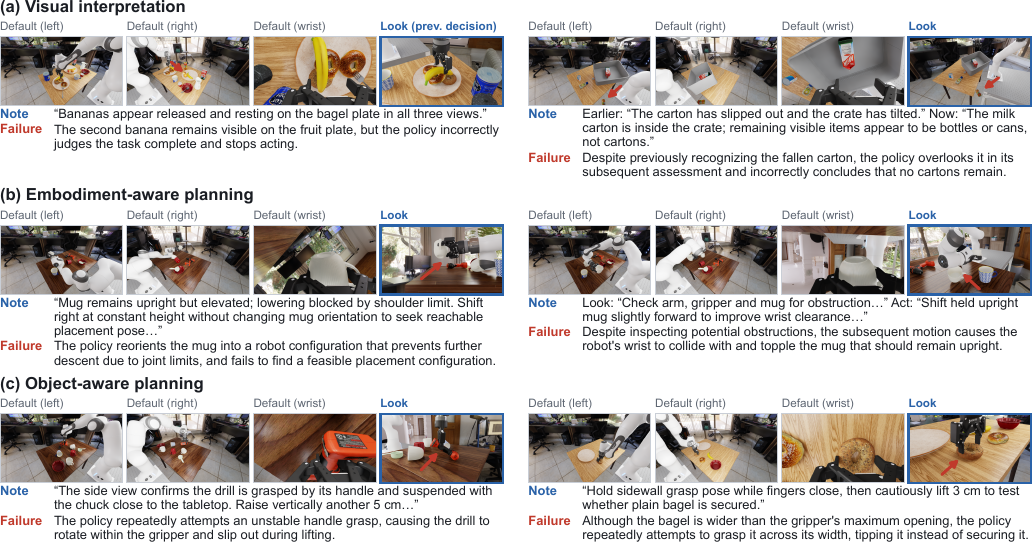}
    \caption{
        Failure cases despite active perception.
        (a) Visual interpretation: the policy overlooks
        task-relevant objects despite their visibility in
        the observations.
        (b) Embodiment-aware planning: the policy fails to
        adequately account for the robot's kinematic
        constraints and potential collisions.
        (c) Object-aware planning: the policy selects
        manipulation strategies that do not adequately
        account for object-specific physical properties.
        Each example presents the default camera observations,
        a selected view, the model's note, and a description
        of the observed failure.
    }
    \label{fig:failure_cases}
\end{figure*}
\section{From Visual Evidence to Actions}

\subsection{From Acquired Information to Decisions}
\label{sec:information_to_action}

To investigate how actively acquired visual information informs subsequent decisions, we qualitatively examine the model's reasoning summaries following \texttt{Look} requests and the resulting actions in \Cref{fig:info_to_action}.

\noindent\textbf{Action Parameterization.}
Actively acquired visual evidence can provide spatial information for determining physical action parameters. In \Cref{fig:info_to_action}(a), before lowering the box into the bin, the policy requests an additional view to assess the clearance beneath the box and its alignment with the bin. Based on the acquired observation, the model estimates the height of the box bottom and determines that a downward displacement of approximately 8\,cm is needed. It then selects an action that lowers the box while maintaining its grasp.

\noindent\textbf{Action Readiness.}
Additional observations can inform not only how to perform an action but also whether the current state is appropriate for its execution. In \Cref{fig:info_to_action}(b), the policy requests an additional view to examine the spatial relationship between the mug base and the table before releasing the gripper. The model observes that the mug is upright and close to the supporting surface, and judges that the remaining small gap allows the mug to settle upon release. It therefore opens the gripper while maintaining the current arm pose, without further positional adjustment.

\noindent\textbf{Sequential Information Gathering.}
Acquired visual information can also help the model identify remaining uncertainty and determine subsequent observations to resolve it. In \Cref{fig:info_to_action}(c), the policy requests an initial view to locate the mug opening and the held spoon before insertion. While the model identifies the center of the mug, it remains uncertain about the relative position of the spoon, which is occluded by the robot. To resolve this uncertainty, it requests another view to inspect the lower end of the spoon and the height of the mug rim. The model then combines spatial information from the two observations to determine the target gripper position and downward displacement.

Together, these examples illustrate how actively acquired visual evidence informs distinct aspects of the decision process: how to act, whether to act, and what to observe next.

\subsection{Effects on Physical Action Outcomes}
\label{sec:physical_action_outcomes}

\noindent\textbf{Physical Action Success.}
To examine whether the benefits of active perception extend to individual physical action outcomes, we evaluate action success rates across four manipulation phases involving physical interactions with objects: Grasping, Lifting, Transport, and Placement. For each phase, we average task-level success rates over tasks with at least three actions in that phase under both observation settings. As shown in \Cref{fig:physical_action_outcomes}(a), Active Views achieves higher success rates than Default Views across all four phases. The success rates of Grasping and Lifting increase from 20.3\% to 48.0\% and from 32.1\% to 63.1\%, respectively, while those of Transport and Placement increase from 73.8\% to 88.9\% and from 49.8\% to 80.7\%, respectively. These results indicate that the benefits of active perception extend across diverse forms of physical interaction rather than being restricted to a particular manipulation phase.

\noindent\textbf{Effectiveness of Failure Recovery.}
To examine how active perception contributes to recovery from physical execution failures, we measure the cumulative recovery rate following a failed grasp as a function of the number of additional grasp attempts. As shown in \Cref{fig:physical_action_outcomes}(b), Active Views recovers from 35\% of grasp failures within a single additional attempt, compared to 16\% for Default Views. This advantage persists across subsequent attempts, with the eventual recovery rate by the end of the episode increasing from 56\% to 80\%. These results suggest that active perception enables the policy to recover from a greater proportion of grasp failures, with higher recovery rates even within a small number of additional physical attempts.

\section{Limitations Beyond Active Perception}
\label{sec:discussion}

The preceding analyses demonstrate that active perception facilitates the acquisition of manipulation-relevant visual information and improves physical action outcomes. Nevertheless, acquiring relevant visual evidence does not guarantee successful manipulation. Through the illustrative failure cases in \Cref{fig:failure_cases}, we examine limitations of MLLM-based robot policies that cannot be addressed through visual information acquisition alone.

\noindent\textbf{Visual Interpretation.}
Active perception improves access to visual information but does not guarantee its accurate interpretation. In the left example of \Cref{fig:failure_cases}(a), the model concludes that both bananas have been transferred to the target plate and terminates manipulation, even though the second banana remains visible on the original plate. In the right example, the model initially recognizes that a carton has fallen onto the floor but fails to identify it in subsequent observations despite its continued visibility, concluding that no cartons remain to be transferred. These cases illustrate that the model can fail to interpret the scene accurately and consistently even when relevant visual evidence is available.

\noindent\textbf{Embodiment-Aware Planning.}
Successful manipulation requires action planning that accounts for both the spatial state of the manipulated object and the physical constraints of the robot itself. In the left example of \Cref{fig:failure_cases}(b), the model successfully reorients the mug into an upright pose but brings the robot into a configuration where joint limits prevent further descent. Despite subsequently recognizing this constraint, the model fails to find a feasible configuration for placing the mug on the table. In the right example, although the model acquires an additional observation to inspect potential obstructions around the robot, its subsequent motion causes the wrist to collide with and topple a mug that should remain upright. These cases highlight the importance of reasoning beyond the current spatial configuration to anticipate the feasibility and physical consequences of planned actions, accounting for the robot's body geometry and kinematic constraints.

\noindent\textbf{Object-Aware Planning.}
Understanding an object's position and orientation alone is insufficient for determining an appropriate manipulation strategy. In the left example of \Cref{fig:failure_cases}(c), the model examines the grasp state of the drill through additional observations but fails to identify a stable grasp strategy, causing the drill to repeatedly rotate within the gripper or slip out during lifting. In the right example, the model repeatedly attempts to grasp the bagel across its width, even though its width exceeds the maximum opening of the gripper, without exploring alternative grasp strategies that exploit its geometry, such as its central hole. These cases highlight the importance of reasoning about manipulation affordances arising from object geometry and physical properties, rather than merely understanding the visual state of objects.

Taken together, these findings suggest that while active perception alleviates limitations in visual information acquisition, reliable manipulation additionally requires accurate visual interpretation, embodiment-aware planning, and effective reasoning about manipulation affordances. Further advances in MLLM-based robot policies therefore require improvements not only in visual information acquisition but also in the ability to reason about and act within the physical world.
\section{Conclusion}
\label{sec:conclusion}

In this work, we systematically investigated the role of active
perception in the manipulation capabilities of MLLM-based robot
policies.
Our experiments demonstrate that general-purpose MLLMs can achieve
substantially improved manipulation performance without additional
training when equipped with the ability to actively acquire visual
information, and that policy-directed viewpoint selection plays
an important role in these improvements.
We further show that these benefits are largely retained when
additional views are reconstructed from existing observations.
Through in-depth trajectory analyses, we reveal how the policy
seeks information according to the manipulation context, acquires
complementary visual evidence, and incorporates it into subsequent
action decisions.
The benefits of active perception are reflected in higher action
success rates across diverse manipulation phases and more effective
recovery from execution failures.
Nevertheless, reliable visual interpretation, embodiment-aware
planning, and reasoning about manipulation affordances remain
important challenges.
By investigating active perception, this work reveals both the
manipulation potential and limitations of general-purpose MLLMs,
highlighting the importance of the interplay between perception
and action in understanding and advancing MLLM-based robot policies.
{
    \small
    \bibliographystyle{ieeenat_fullname}
    \bibliography{main}
}
\clearpage
\onecolumn
\setcounter{page}{1}
\begin{center}
  {\Large\textbf{\thetitle}}\\[0.5em]
  {\Large Supplementary Material}
\end{center}

\setcounter{section}{0}
\setcounter{table}{0}
\setcounter{figure}{0}
\setlength{\parindent}{0pt}
\renewcommand{\thesection}{\Alph{section}}     
\renewcommand{\thetable}{S\arabic{table}}      
\renewcommand{\thefigure}{S\arabic{figure}}    
\renewcommand{\theHsection}{supp.\Alph{section}}
\renewcommand{\theHtable}{supp.\arabic{table}}
\renewcommand{\theHfigure}{supp.\arabic{figure}}

\section{Experimental Details}
\label{supp:setup}

\subsection{Benchmarks}
\label{supp:bench}

\begin{table}[!htbp]
\centering
\small
\caption{\textbf{The 17 RoboLab tasks used in our experiments.} $T$ denotes the episode time limit (15\,Hz control). Success conditions are summarized from the benchmark definitions; ``released'' indicates that the gripper is no longer in contact with the object. The task selection criteria are detailed in~\Cref{supp:tasks}.}
\label{tab:supp_robolab_tasks}
\renewcommand{\arraystretch}{1.12}
\begin{tabular}{@{}l r >{\raggedright\arraybackslash}p{0.36\textwidth} >{\raggedright\arraybackslash}p{0.33\textwidth}@{}}
\toprule
Task & $T$ (s) & Instruction & Success condition \\
\midrule
BagelsOnPlate & 60 & Put the bagels on the plate & both bagels resting on the large plate \\
CoffeePotInBin & 60 & Put the coffee pot in the grey bin & coffee pot inside the grey bin, released \\
FoodPacking1Boxes & 60 & Pack boxed foods into the bin & cracker box inside the bin \\
KeyboardOutOfBin & 60 & Take the keyboard out of the bin and put it on the table & keyboard resting on the table \\
LargerObjectRaisinBoxInBin & 30 & Place the larger object in the grey bin. & larger raisin box inside the grey bin, released \\
MoveBananaToBagelPlate & 90 & Move the bananas to the bagel plate & both bananas on the small (bagel) plate, released \\
PickDrill & 40 & Pick up the cordless drill. & cordless drill held by the gripper \\
PickUpGreenObject & 30 & Pick up the green vegetable block & frozen-vegetable block held and at least 5\,cm above the table \\
RecycleCartonsOnBox & 90 & Put the cartons that can be recycled on the box & milk and orange-juice cartons resting on the brown box \\
RecycleCartonsVerticalCrate & 90 & Put the cartons that can be recycled in the vertical crate & milk and orange-juice cartons inside the vertical crate \\
ReorientAllMugs & 90 & Reorient all the mugs upright so that the opening is facing upwards. & red, ceramic and sideways white mugs each grasped and left upright, released \\
ReorientRedMug & 60 & Put the red mug upright so that the opening is facing upwards. & red mug grasped and left upright, released \\
ReorientWhiteMugs & 60 & Make sure all the white mugs are upright so that the opening is facing upwards. & sideways white mug grasped and left upright, released \\
ToolsPickingDrill & 60 & Select the cordless drill and put it on the table & cordless drill resting on the table \\
ToolsPickingHammer & 60 & Select the blue hammer and put it on the table & blue hammer resting on the table \\
UtensilsInMug & 90 & Put the fork and spoon in the ceramicmug & fork and spoon inside the ceramic mug, released \\
WhiteMugInCenterOfTable & 30 & Put the white mug in the center of the table. & white mug grasped, then released within 5\,cm of the table center \\
\bottomrule
\end{tabular}
\end{table}

\begin{table}[!htbp]
\centering
\small
\caption{\textbf{The six Ditto-Bench Hard tasks used in our experiments.} The ``Hard setting'' column summarizes the key geometric and physical constraints at the Hard difficulty level, while the task goals remain unchanged across difficulty levels. Each episode is limited to 450 control steps (15\,s at 30\,Hz). At reset, fixture poses are perturbed by up to $\pm 1$\,cm in the horizontal plane and $\pm 10^\circ$ in yaw.}
\label{tab:supp_ditto_tasks}
\renewcommand{\arraystretch}{1.12}
\begin{tabular}{@{}l >{\raggedright\arraybackslash}p{0.25\textwidth} >{\raggedright\arraybackslash}p{0.27\textwidth} >{\raggedright\arraybackslash}p{0.30\textwidth}@{}}
\toprule
Task & Instruction & Hard setting & Success condition \\
\midrule
Slanted board & Pull the blue board completely out of the slot. &
  slot tilted 28$^\circ$ in pitch and rotated 30$^\circ$ in yaw and roll &
  the board's whole trailing edge clears the slot mouth by 2\,mm \\
Odd geometry & Pick up the blue object and put it in the basket. &
  rounded, pointed football shape ($7\times16\times7$\,cm), surface friction 0.05 &
  the object's full horizontal footprint inside the basket, released \\
Precision insert & Insert the yellow object fully into the matching slot. &
  rectangular peg ($5.6\times3.6$\,cm) instead of a round one, 2\,mm clearance &
  peg inside the matching bore and resting on its floor, released and still for 1\,s \\
Stand object & Keep the orange object upright with its gray base down, without the robot arm or gripper touching it. &
  narrow base (1.6\,cm radius) under a wider upper box ($10\times4.8$\,cm); starts lying on its side &
  standing on its gray base within 10$^\circ$ of vertical, upper part clear of the table, at rest and untouched
  by the robot for 3\,s \\
Tool drawer & Use the blue tool to open the drawer. &
  a fixed eave above the handle blocks a vertical approach; heavier drawer slide &
  drawer opened 10.5\,cm by the held tool and kept open for 0.5\,s; opening it by direct gripper contact fails
  the episode \\
Unlock ring & Take the blue open ring off the fixed bridge. &
  ring pitched 90$^\circ$, so its opening sits above the beam and must be rotated into line &
  the whole ring clears every part of the bridge by 2\,mm (holding allowed) \\
\bottomrule
\end{tabular}
\end{table}

\begin{figure}[!htbp]
    \centering
    \includegraphics[width=1\linewidth]{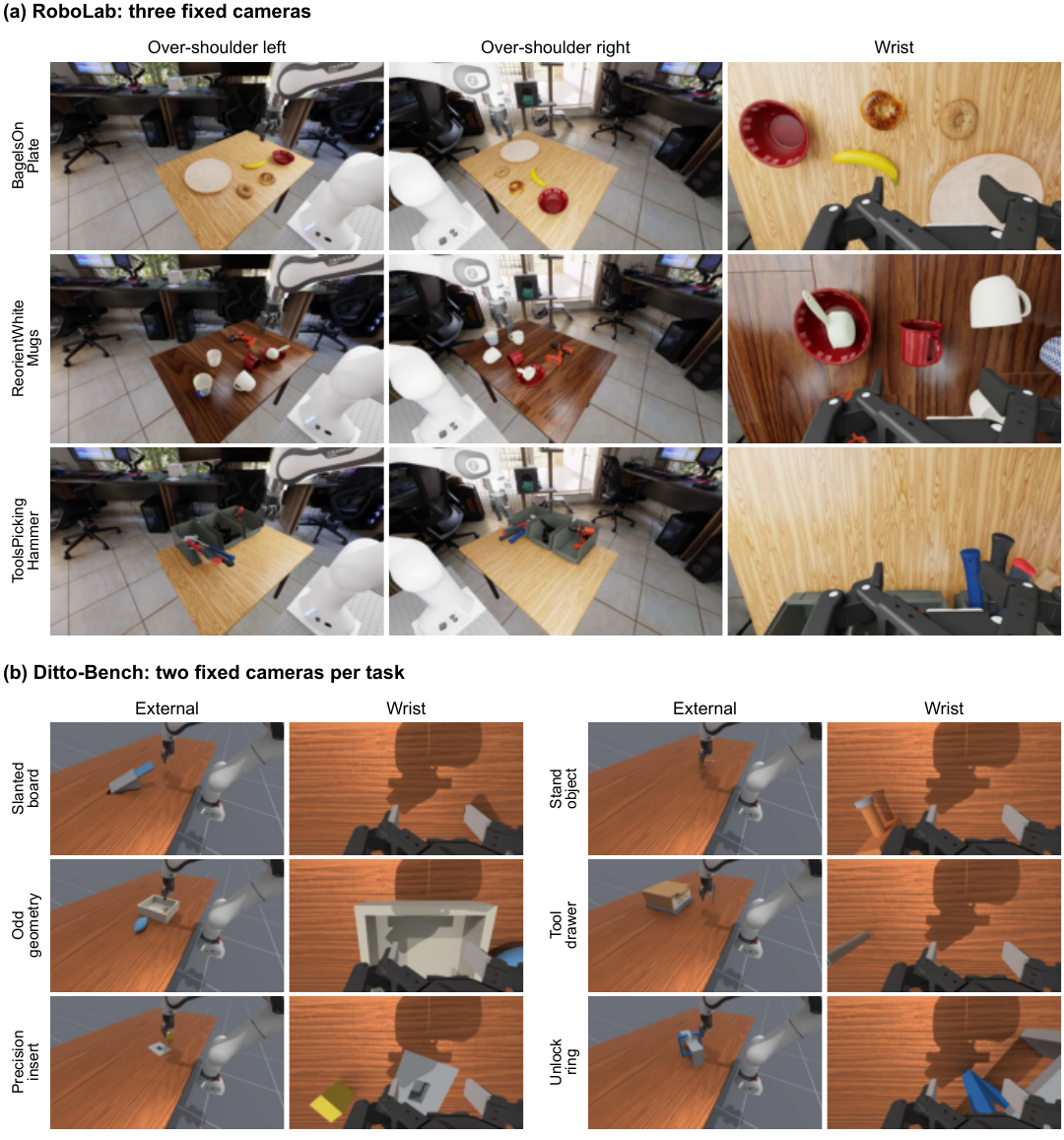}

\caption{\textbf{Default camera observations in RoboLab and Ditto-Bench.}
(a) RoboLab provides three fixed RGB camera views: \texttt{over-shoulder left}, \texttt{over-shoulder right}, and \texttt{wrist}. Representative observations are shown for three manipulation tasks.
(b) Ditto-Bench provides two fixed RGB camera views per task: \texttt{external} and \texttt{wrist}, shown across all six Hard tasks.
}

    \label{fig:supp_default_views}
\end{figure}

We evaluate our approach on two robotic manipulation benchmarks, RoboLab~\cite{yang2026robolab} and Ditto-Bench Hard~\cite{long2026astra}. These benchmarks cover diverse object manipulation, spatial reasoning, and contact-rich manipulation tasks, while providing different robot configurations and control interfaces. \Cref{fig:supp_default_views} illustrates the default camera observations in both benchmarks. \Cref{tab:supp_robolab_tasks,tab:supp_ditto_tasks} summarize the task instructions, evaluation settings, and success conditions.

\paragraph{RoboLab.}
RoboLab simulates a DROID-style robotic manipulation setup consisting of a Franka Panda arm equipped with a Robotiq 2F-85 gripper, operating at 15\,Hz. The environment provides three predefined RGB-D camera views: left over-shoulder, right over-shoulder, and wrist. \Cref{fig:supp_default_views} (a) shows representative observations from these cameras across three manipulation tasks.
We evaluate 17 selected tasks that highlight the manipulation limitations of existing GPT-6 Astra-based robot policies. The task selection criteria are detailed in \Cref{supp:tasks}. Each task specifies a natural-language instruction, an episode time limit, a binary success condition, and a task progress score. \Cref{tab:supp_robolab_tasks} lists the instructions, time limits, and success conditions for all 17 tasks.

\paragraph{Ditto-Bench.}
Ditto-Bench is built on ManiSkill 3 and SAPIEN and uses a Franka FR3 arm equipped with a Robotiq 2F-85 gripper. We evaluate all six tasks at the Hard difficulty level: Slanted board, Odd geometry, Precision insert, Stand object, Tool drawer, and Unlock ring.
These tasks involve constrained object extraction, grasping irregular objects, precise insertion, object reorientation, tool-mediated manipulation, and geometric disentanglement. The Hard difficulty introduces additional constraints on object geometry, clearance, friction properties, or accessible manipulation directions while preserving the underlying task objectives.
Each task provides two predefined RGB camera views, external and wrist, as illustrated in \Cref{fig:supp_default_views}(b). \Cref{tab:supp_ditto_tasks} provides the exact task instructions, Hard-level configurations, and success conditions. Episodes run at 30\,Hz for up to 450 control steps (15\,s). To introduce variability in the initial configurations, fixture poses are perturbed by up to $\pm 1$\,cm in the horizontal plane and $\pm 10^\circ$ in yaw.

\paragraph{Evaluation Episodes.}
For RoboLab, we evaluate five episodes per task and method, following the evaluation protocol of~\citet{yang2026astranomy}. For Ditto-Bench Hard, we evaluate ten episodes per task and method. In both benchmarks, we evaluate Default Views and Active Views using matched initial environment configurations to ensure consistent comparisons.
We report binary task success rates for both benchmarks, along with benchmark-specific progress metrics: task score for RoboLab and peak task progress for Ditto-Bench.

\clearpage
\subsection{Compared Methods}
\label{supp:baselines}

We compare Active Views with Default Views and several MLLM-based robot policy configurations and trained robot foundation models evaluated on RoboLab by \citet{yang2026astranomy}.

\paragraph{Direct.}
Direct Policy uses GPT-6 Astra \citep{long2026astra} to generate robot actions directly from task instructions, camera observations, and robot proprioception without a separate agentic framework.
At each decision step, the model predicts an action chunk that is executed before the next observation is provided.
\citet{yang2026astranomy} consider three action representations:
\emph{Direct EEF} predicts absolute end-effector poses and gripper commands;
\emph{Direct joint} predicts robot joint positions and gripper commands;
and \emph{Direct B-spline} predicts control points defining a smooth joint-space trajectory.
For Default Views, we adopt the Direct EEF configuration, retaining its robot-control instructions and action interface while additionally providing the previous decision's stated intent and action targets sent for execution (\Cref{eq:direct_policy}).
Active Views additionally allows the same frozen MLLM to acquire observations from viewpoints of its choice before generating physical actions (\Cref{eq:look_act_policy}).

\paragraph{Agentic.}
Agentic Policy uses GPT-6 Astra within a persistent Codex session that maintains interaction history across the episode.
The agent can use tools for visual inspection, numerical computation, and action execution, allowing it to reason over previous observations and execution outcomes before generating subsequent robot actions.
Unlike Direct Policy, which produces action chunks through individual model calls, Agentic Policy maintains a persistent context and supports multi-step tool-assisted decision-making.

\paragraph{Orchestrated.}
Orchestrated Policy combines GPT-6 Astra with Cosmos3-Nano-Policy, a trained robot foundation model.
Cosmos3-Nano-Policy proposes robot action chunks, while Astra acts as a supervisory agent that reviews the proposed actions and can intervene when necessary.
This configuration separates action generation by the learned policy from higher-level monitoring and intervention by the MLLM.

\paragraph{Robot Foundation Models.}
We additionally compare against \emph{Cosmos3-Nano-Policy} and $\pi_{0.5}$.
Cosmos3-Nano-Policy is a world action model trained to generate robot actions from visual observations and task instructions, whereas $\pi_{0.5}$ is a vision-language-action model for general-purpose robotic manipulation.
Unlike the MLLM-based policies, these models directly predict robot actions using learned visuomotor policies.

\paragraph{Active Views (Ours).}
Active Views extends Default Views by allowing the same frozen GPT-6 Astra model to request additional visual observations before executing physical actions.
At each decision step, the model can issue up to three \texttt{Look} requests, specifying the desired camera position, viewing target, and field of view.
The returned observations are incorporated into the model's context, after which it may request another view or generate an action chunk through the same EEF action interface.
We evaluate two variants with different observation generation mechanisms.
\emph{Active Views (Oracle)} renders the requested views from the complete simulator state, which is used only for observation generation and is not directly accessible to the policy, whereas \emph{Active Views (Recon.)} renders them from a 3D reconstruction of the current RGB-D measurements from the predefined cameras, as detailed in \Cref{supp:recon}.
Both variants use the same frozen model, predefined camera observations, action representation, and previous-decision context as Default Views.
For RoboLab, we use the per-task results reported by \citet{yang2026astranomy} for Direct EEF, Direct joint, Direct B-spline, Agentic, Orchestrated, Cosmos3-Nano-Policy, and $\pi_{0.5}$.
Our Default Views and Active Views results are obtained using the same evaluation harness and matched initial states.

\subsection{RoboLab Task Selection}
\label{supp:tasks}

We select RoboLab tasks based on the per-task results reported by \citet{yang2026astranomy}, focusing on tasks that highlight the manipulation limitations of existing GPT-6 Astra-based robot policies. Specifically, we select tasks satisfying at least one of the following criteria:
\begin{itemize}
    \item The success rates of Direct EEF, Agentic, and Orchestrated are all at most 40\%.
    \item Agentic exceeds Direct EEF in success rate by at least 40 percentage points, while all Direct variants (EEF, joint, and B-spline) achieve success rates below 80\%.
\end{itemize}
To limit simulation and API costs, we consider only tasks with an episode time limit of $T\leq90$\,s. We exclude two tasks for which reliable evaluation is difficult: CookingPickPastaTool, whose success check already fails in the initial state with the tool in its holder, and FruitsOnionToPlate, whose instruction ambiguously specifies the target plate. This selection procedure yields 17 tasks, listed in \Cref{tab:supp_robolab_tasks}.

\subsection{Policy and Look Interface}
\label{supp:interface}

We describe the implementation details of Default Views and Active Views. Within each benchmark, both observation settings share the same underlying MLLM, default observations, physical action interface, and protocol for providing previous decision records. Active Views additionally provides a Look interface for requesting visual observations.

\paragraph{Model and Inference.}
We implement the MLLM-based robot policy using frozen general-purpose MLLMs through the Responses API, primarily evaluating GPT-6 Astra and additionally evaluating GPT-6 Sol on RoboLab \citep{openai2026astra}. For RoboLab, we set the reasoning effort to \texttt{medium} and limit the maximum output to 8{,}192 tokens per API call. We use \texttt{tool\_choice: required} to ensure that the model selects an available tool at each call. Under Default Views, the model uses the physical action tool, while under Active Views, it can additionally invoke the \texttt{look} tool to request visual observations.
Reasoning summaries are recorded for post-hoc trajectory analysis but are not included in subsequent decision contexts. If the model produces an invalid tool call, it is given up to two repair attempts using the same observation. If all attempts fail, the robot holds its current position for that decision step.

\paragraph{Observations and Decision History.}
At each physical decision step, the policy receives the task instruction, visual observations, and robot proprioception. The observation formats and decision history configurations follow the respective benchmark protocols.

\noindent\textbf{RoboLab.} Following \citet{yang2026astranomy}, the default observations at each physical decision step include up to three chronological observation frames sampled seven control steps apart within a 15-step history window. Only one frame is available at the beginning of an episode. Each frame contains RGB images from the three predefined cameras (left over-shoulder, right over-shoulder, and wrist), along with synchronized joint positions, end-effector pose, and gripper state. Images are resized so that their maximum dimension does not exceed 384 pixels, encoded as JPEG, and provided with the API image detail setting \texttt{low}.
From the second physical decision step onward, the model additionally receives a record of the preceding decision. This record includes the model's stated action intent, the action targets sent for execution after applying safety limits, and whether any targets were modified. Under Active Views, the record also includes the viewpoints requested during the preceding decision, their associated textual notes, and the returned images. These records are explicitly identified as historical information rather than the current robot state. In particular, previously commanded action targets are distinguished from measured robot states, and the policy relies on newly acquired observations to assess the outcome of its actions.

\noindent\textbf{Ditto-Bench.} Each observation contains RGB images from two predefined cameras (external and wrist) at their native resolution of $640\times360$, encoded as PNG with the default API image detail setting. Robot proprioception includes the end-effector pose expressed in the robot-root frame, arm joint positions, gripper closure normalized to $[0,1]$, and the number of remaining control steps.
Unlike RoboLab, Ditto-Bench does not provide a separate summary of the immediately preceding decision. Instead, following \citet{long2026astra}, the policy retains the conversation history of up to ten previous physical decision steps. These turns preserve the corresponding observations and tool calls, including any Look images acquired under Active Views. Within each benchmark, Default Views and Active Views use the same default observation format and decision history protocol, with Active Views additionally retaining Look requests and their results.

\paragraph{Physical Action Interface.} 
The two benchmarks use different action interfaces.

\noindent\textbf{RoboLab.} The policy executes actions through the \texttt{emit\_eef\_actions} tool, which specifies a variable-length chunk of 3--15 absolute end-effector targets. Each target is represented as an eight-dimensional vector, $[x,y,z,q_w,q_x,q_y,q_z,g]$, where $(x,y,z)$ denotes the end-effector position, $(q_w,q_x,q_y,q_z)$ represents its orientation as a quaternion, and $g$ is the binary gripper command. The position and orientation are expressed in the robot-root frame. Each tool call also includes a textual note $m_t$ describing the intended action.
The generated targets are applied sequentially at 15\,Hz, with one target per control step and no interpolation between model-generated targets. For safety, consecutive target changes are limited to 2\,cm in translation and 0.1\,rad in rotation. These limits may modify the targets sent for execution, resulting in smaller movements than originally requested by the model. The policy then determines its next action based on the newly observed robot state.

\noindent\textbf{Ditto-Bench.} The policy uses the \texttt{move\_by} tool to specify a relative end-effector displacement and an absolute gripper closure command, accompanied by a textual note describing the intended action. Translation and rotation components are limited to $\pm 6$\,cm and $\pm 0.075$\,rad, respectively, while gripper closure is normalized to $[0,1]$. The commanded motion is executed at 30\,Hz for up to five control steps. The policy also has access to \texttt{done} and \texttt{give\_up}, allowing it to explicitly terminate an episode upon task completion or abandonment.

\paragraph{Active Observation Acquisition.}
Active Views augments the benchmark-specific physical action interface with a \texttt{look} tool, allowing the same frozen MLLM to acquire additional visual observations before selecting a physical action.
Each Look request specifies a virtual camera viewpoint $v=(\mathbf{e},\mathbf{c},\phi)$, where $\mathbf{e}$ denotes the camera position, $\mathbf{c}$ is the viewing target, and $\phi$ is the vertical field of view. The request also includes a textual note describing the intended observation. The camera position and viewing target are specified in the robot-root frame, and the vertical field of view is clamped to $[10^\circ,90^\circ]$.
The viewing direction is determined by the camera position and target. The image-up direction is defined by projecting the robot-root $+z$ axis onto the plane perpendicular to the viewing direction. For views within $5^\circ$ of vertical, the robot-root $+x$ axis is used as the image-up reference instead to avoid an unstable orientation definition. The Look tool response provides the applied camera pose, normalized focal lengths, and image axes expressed in the robot-root frame, following the same camera-coordinate conventions as the predefined observations.

\noindent\textbf{RoboLab.} Each Look request renders a $1280\times720$ RGB image, which is resized and encoded using the same preprocessing pipeline as the predefined camera images before being provided to the model.

\noindent\textbf{Ditto-Bench.} Look images are rendered at $640\times360$ and provided as PNG images at their original resolution, matching the predefined camera observations.
In both benchmarks, Look requests leave the physical state unchanged. The acquired observation, including the RGB image and its associated camera parameters, is incorporated into the current decision context, allowing the model to request another viewpoint or proceed with a physical action.
We allow at most three Look requests per physical decision step, with invalid requests also counting toward this budget. Once the budget is exhausted, no further Look requests are permitted within that decision step.

\clearpage
\section{Reconstructed Views}
\label{supp:recon}

\subsection{Implementation}
\label{supp:recon_impl}

Active Views (Recon.) generates requested views from a 3D reconstruction of the current RGB-D measurements from the predefined cameras, without access to the complete environment state for observation generation.
Active Views (Oracle) and Active Views (Recon.) share the same frozen MLLM, Look interface, viewpoint parameterization, and image preprocessing, differing in their observation generation mechanisms and corresponding instructions.

\paragraph{Point-cloud reconstruction.}
For each Look request, we construct a colored point cloud from the current RGB-D observations of the three predefined RoboLab cameras: left over-shoulder, right over-shoulder, and wrist (\Cref{fig:supp_default_views}(a)).
Each camera provides RGB and depth images at $1280\times720$ resolution, together with calibrated intrinsics and current extrinsics.
The point cloud is reconstructed independently for each Look request using the latest observations, without accumulating geometry across requests.
Valid depth pixels with finite, positive values below 4\,m are back-projected into the robot-root frame using the corresponding camera calibration, excluding pixels belonging to the robot.
We sequentially fuse points from the three cameras, removing previously accumulated points that project more than 1\,cm in front of the observed surface of the camera being incorporated to resolve inconsistencies between camera observations.
The resulting points are quantized to a 1\,mm voxel grid, retaining the most recently added point in each occupied voxel.

\paragraph{View rendering.}
Given a requested viewpoint $v=(\mathbf{e},\mathbf{c},\phi)$, we render the reconstructed point cloud using the same camera parameterization and orientation conventions as Oracle Views.
The output resolution is $1280\times720$.
Colored points are projected onto the image plane and rendered as z-buffered square splats, with their sizes determined by the projected voxel extent and a maximum radius of 3 pixels.
Uncovered pixels remain black in the rendered point cloud, indicating regions without reconstructed scene geometry.
The robot is rendered separately using its known geometry and current joint configuration, and composited with the reconstructed scene through depth testing to preserve occlusion relationships.
The resulting RGB image undergoes the same encoding and resizing procedure as observations generated under Active Views (Oracle) before being returned to the model.

\paragraph{Reconstruction-specific instructions.}
Active Views (Recon.) uses the same Look interface as Active Views (Oracle), with additional instructions indicating that the returned images are generated from the current RGB-D measurements and that regions not captured by the predefined cameras appear black.
The corresponding prompt instructions are provided in \Cref{sec:supp_policy_prompts}.

\subsection{Oracle vs.\ Reconstructed Views}
\label{supp:recon_qual}

We compare oracle and reconstructed views to examine how well RGB-D reconstruction preserves manipulation-relevant visual information and how incomplete scene geometry may affect subsequent physical decisions.

\begin{figure}[!htbp]
    \centering
    \includegraphics[width=1\linewidth]{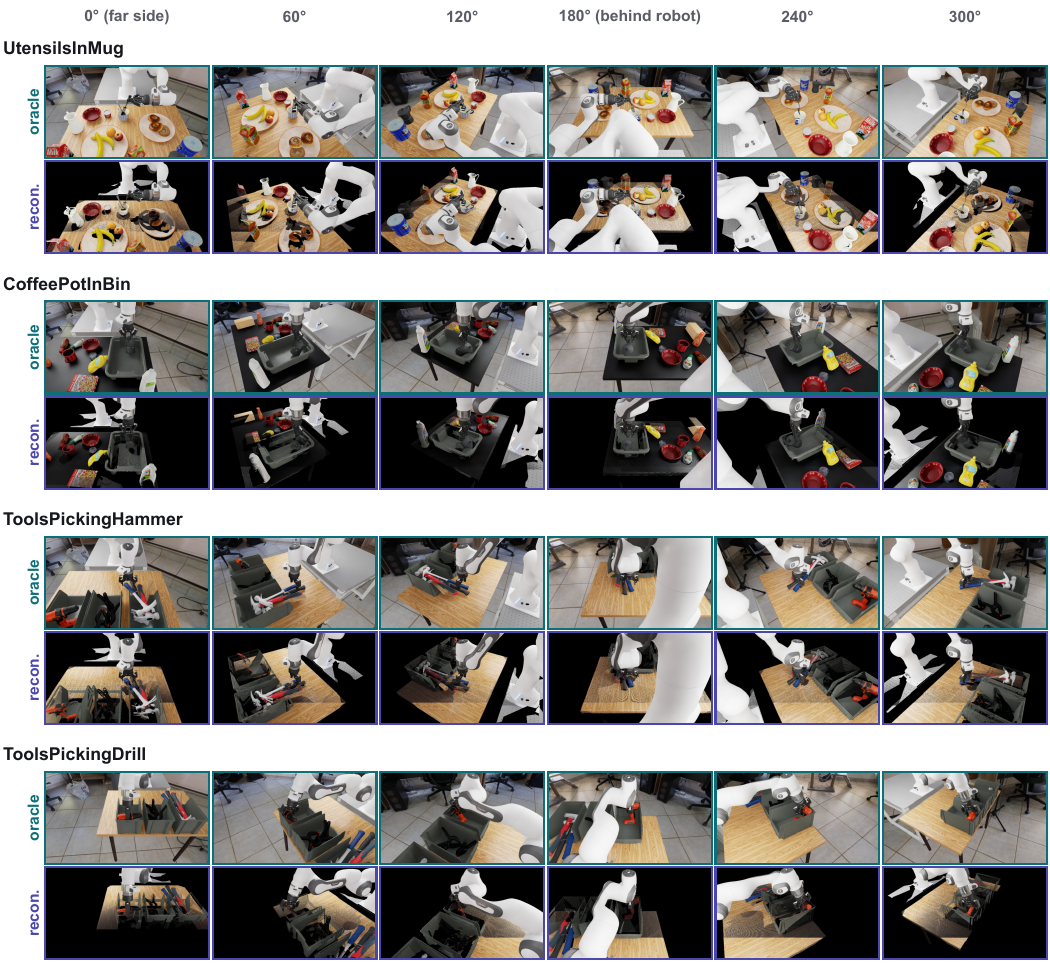}
    \caption{\textbf{Scene coverage in oracle and reconstructed views.} For each of the four RoboLab examples, the same physical scene is rendered from six viewpoints around the workspace using the complete simulator state (oracle) and a scene reconstructed from existing RGB-D measurements (recon.). The viewpoints are placed at a radius of 0.85\,m and an elevation of $45^\circ$, with azimuth angles ranging from $0^\circ$ to $300^\circ$ in $60^\circ$ increments. Reconstructed views preserve much of the geometry captured by the predefined cameras, while unobserved surfaces may appear incomplete or absent, producing black regions and gaps. These differences vary with viewing direction and become more apparent when novel viewpoints expose surfaces not captured by the predefined cameras.}
    \label{fig:supp_recon_scene}
\end{figure}

\begin{figure}[!htbp]
    \centering
    \includegraphics[width=1\linewidth]{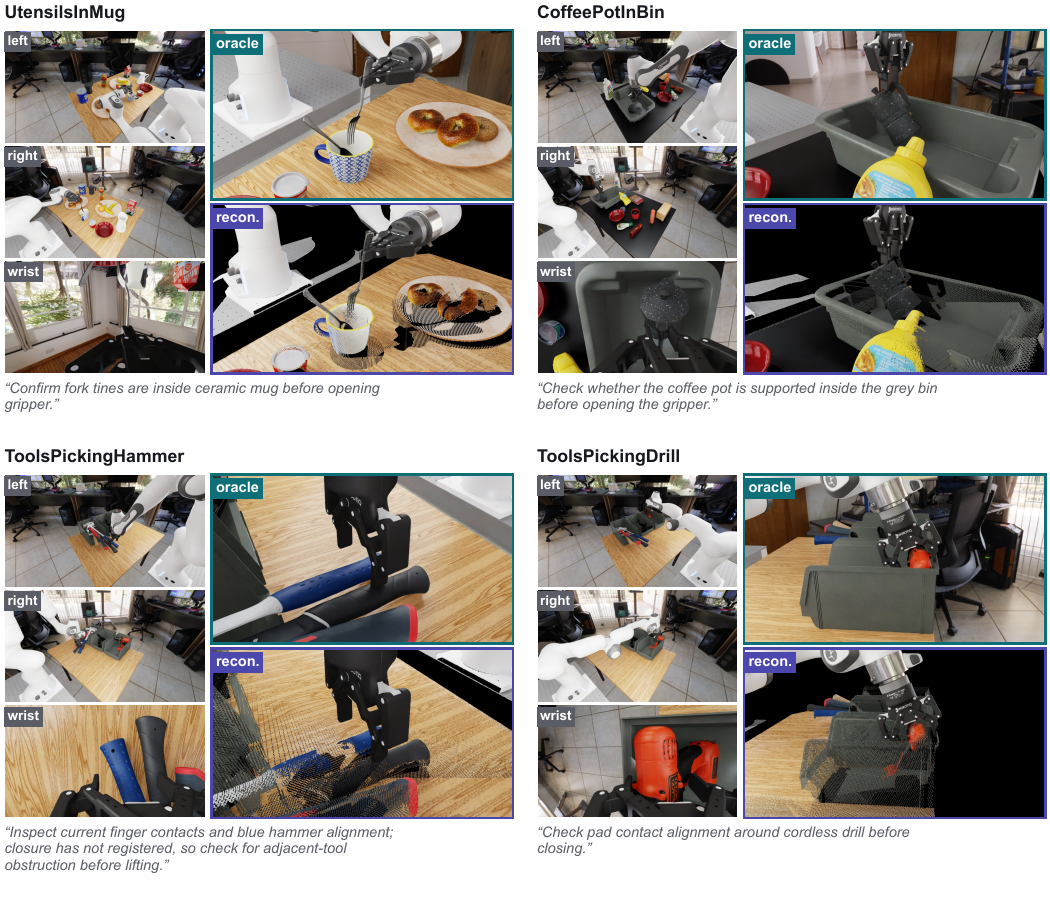}
    \caption{\textbf{Oracle and reconstructed observations at identical requested viewpoints.} Each example corresponds to a Look request made under Active Views (Recon.) during manipulation. The scene state at the time of the request is restored, and the same viewpoint is rendered from the complete simulator state (oracle) and the reconstructed point cloud (recon.). RGB observations from the three predefined cameras used for reconstruction are shown on the left, with the model's stated observation purpose below each example. In UtensilsInMug and CoffeePotInBin, reconstructed views preserve task-relevant spatial relationships despite incomplete scene geometry. In ToolsPickingHammer and ToolsPickingDrill, fragmented object geometry and incomplete surrounding surfaces make local contact and alignment relationships more difficult to assess.}
    \label{fig:supp_recon_cases}
\end{figure}

\paragraph{Scene Coverage.}
\Cref{fig:supp_recon_scene} compares four RoboLab scenes from six viewpoints around the workspace, illustrating how reconstruction coverage varies with viewing direction. Reconstructed views preserve much of the geometry captured by the predefined cameras, including task objects, supporting surfaces, and parts of the manipulation workspace. However, surfaces not captured by these cameras may appear incomplete or be absent. Such differences become particularly apparent when novel viewpoints expose unobserved object surfaces or container interiors. While oracle rendering uses the complete simulator state, reconstruction cannot recover geometry that is absent from the original RGB-D measurements.

\paragraph{Preservation of Manipulation-Relevant Information.}
\Cref{fig:supp_recon_cases} compares four viewpoints requested under Active Views (Recon.) during manipulation. For each example, we restore the scene state at the time of the Look request and render the same viewpoint from the complete simulator state and the reconstructed point cloud. This allows us to compare the visual information provided by the two observation generation mechanisms under identical scene states and camera viewpoints.

In UtensilsInMug, the reconstructed view preserves the relative spatial relationship between the fork and mug despite incomplete surrounding geometry, providing visual evidence relevant to assessing the insertion state. Similarly, in CoffeePotInBin, the pot and bin remain sufficiently visible to assess their relative placement. In ToolsPickingHammer and ToolsPickingDrill, however, fragmented object geometry and incomplete surrounding surfaces make local contact and alignment relationships more difficult to assess. These examples illustrate that reconstructed views can provide manipulation-relevant spatial information despite incomplete scene geometry, although the loss of geometric details may limit the visual evidence available for subsequent decisions.

\begin{figure}[!htbp]
    \centering
    \includegraphics[
        width=\linewidth
    ]{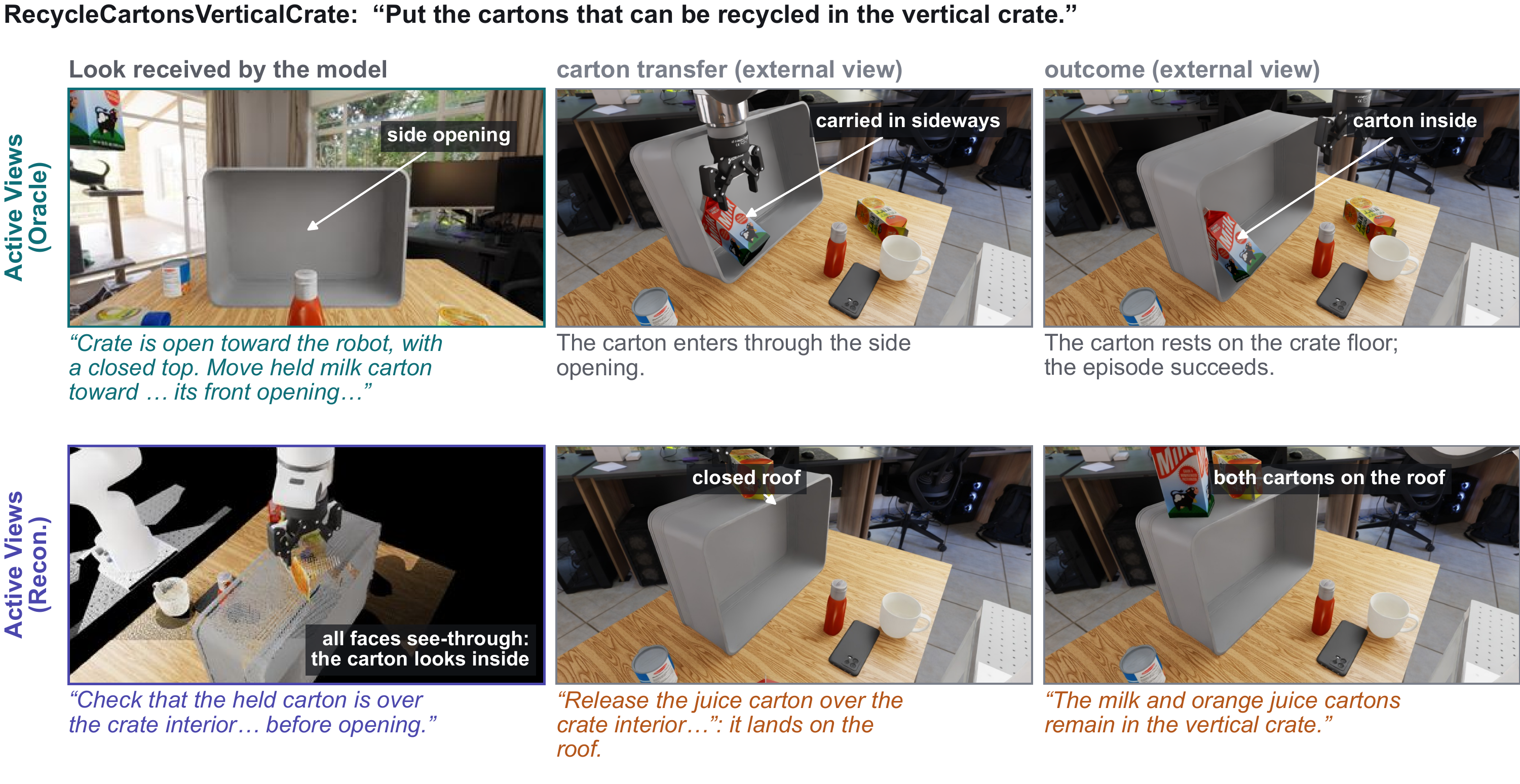}

\caption{\textbf{Failure associated with incomplete reconstructed geometry in RecycleCartonsVerticalCrate.} The crate has a side opening facing the robot and a closed top. Direct+Look (oracle) succeeds in four out of five episodes, while Direct+Look (recon.) does not succeed in any of the five episodes. \textbf{Top:} In a successful oracle trajectory, the model identifies the side opening through an additional observation and revises its initial top-down placement plan to insert the carton from the side. \textbf{Bottom:} In a reconstruction trajectory, incomplete representation of the crate surfaces makes the distinction between the side opening and closed top less apparent. The model places the cartons on the crate roof while incorrectly assessing them as being inside. The left panels show Look observations received by the model, while the middle and right panels show external views rendered from recorded simulator states for analysis and not provided to the model. The two rows depict separate episodes rather than a direct comparison at an identical scene state.}
\label{fig:supp_failure_recon}

\end{figure}

\paragraph{Failure Case: Incomplete Scene Geometry.}
To illustrate how such limitations may affect manipulation decisions, we examine two trajectories for RecycleCartonsVerticalCrate in \Cref{fig:supp_failure_recon}. The task requires inserting recyclable cartons through the side opening of a vertically oriented crate with a closed top.

Under Active Views (Oracle), the model initially plans to move the grasped carton above the crate. An additional observation reveals that the crate is open toward the robot and closed at the top. The model subsequently revises its placement plan, moves the carton toward the side opening, and successfully inserts it into the crate.
Under Active Views (Recon.), the interior geometry and surrounding surfaces of the crate are incompletely represented, making the distinction between the open side and closed top less apparent. The model interprets the crate as having an opening at the top and proceeds with a placement strategy based on this interpretation. By the end of the episode, both cartons rest on the closed top surface, although the model incorrectly assesses them as having been placed inside.
These examples illustrate how incomplete scene geometry may affect both manipulation planning and goal verification. 

\paragraph{Task-Level Performance.}
As shown in \Cref{tab:tasks}, Active Views (Recon.) achieves a success rate of 49.4\% and an average task score of 72.2\% across the 17 RoboLab tasks, compared with 56.5\% and 77.8\% for Active Views (Oracle). Despite the limitations of RGB-D reconstruction, Active Views (Recon.) retains substantial improvements over Default Views, which achieves a success rate of 22.4\% and an average task score of 51.6\%.

The performance differences between Active Views (Oracle) and Active Views (Recon.) vary across tasks. For instance, in RecycleCartonsVerticalCrate, Active Views (Oracle) succeeds in four out of five episodes, whereas Active Views (Recon.) fails in all five episodes. Nevertheless, the aggregate results indicate that much of the benefit of active perception is retained when requested observations are generated from existing RGB-D measurements without access to the complete environment state.

\clearpage
\section{Additional Results}
\label{supp:results}

\subsection{API Cost and Physical Execution Length}
\label{supp:cost_length}

\Cref{tab:cost,tab:len} provide per-task API costs and physical execution lengths for successful episodes on RoboLab, complementing the aggregate results reported in the main paper. For each configuration, both metrics are first averaged over successful episodes within each task and then averaged across tasks with at least one successful episode.

\vspace{0.2in}
\begin{minipage}{\textwidth}
\centering
\footnotesize
\setlength{\tabcolsep}{5pt}
\renewcommand{\arraystretch}{1.12}
\captionof{table}{\textbf{API cost per successful episode} (USD) on the tasks in Table~\ref{tab:tasks}. Task-level values are averaged over successful episodes; the Average row is the unweighted mean across tasks with at least one success. Token prices are \$10/M input, \$1/M cached input, and \$50/M output. A dash indicates no successful episodes.}
\label{tab:cost}
\begin{tabular*}{\textwidth}{@{\extracolsep{\fill}}l r c c c c c@{}}
\toprule
Task & $T$ (s)
& Direct EEF & Agentic & Orch.
& Direct & Direct+Look \\
\midrule
\multicolumn{7}{@{}l}{\textit{Group A: Low baseline success}} \\
\addlinespace[2pt]

BagelsOnPlate
& 60 & -- & -- & -- & -- & 4.07 \\

CoffeePotInBin
& 60 & -- & 16.20 & -- & -- & 1.48 \\

PickDrill
& 40 & -- & -- & -- & -- & 2.97 \\

RecycleCartonsOnBox
& 90 & -- & -- & -- & -- & -- \\

ReorientAllMugs
& 90 & -- & 101.15 & -- & -- & -- \\

ToolsPickingDrill
& 60 & -- & -- & -- & -- & 0.84 \\

ToolsPickingHammer
& 60 & 5.13 & 36.87 & 28.16 & 2.39 & 5.72 \\

UtensilsInMug
& 90 & 5.32 & 73.11 & 29.28 & -- & 2.18 \\

\midrule
\multicolumn{7}{@{}l}{\textit{Group B: Agentic advantage}} \\
\addlinespace[2pt]

FoodPacking1Boxes
& 60 & 1.70 & 18.50 & 14.47 & 0.73 & 0.83 \\

KeyboardOutOfBin
& 60 & -- & 21.38 & 26.06 & 3.05 & 2.76 \\

LargerObjectRaisinBoxInBin
& 30 & 1.55 & 16.40 & 14.69 & 0.93 & 0.86 \\

MoveBananaToBagelPlate
& 90 & 2.97 & 54.95 & 27.49 & 3.05 & 1.41 \\

PickUpGreenObject
& 30 & 0.90 & 17.43 & -- & -- & 1.51 \\

RecycleCartonsVerticalCrate
& 90 & -- & 62.01 & 40.44 & 2.74 & 3.12 \\

ReorientRedMug
& 60 & 3.33 & 15.39 & 21.31 & 0.89 & 3.64 \\

ReorientWhiteMugs
& 60 & 3.08 & 12.04 & 13.66 & 5.03 & -- \\

WhiteMugInCenterOfTable
& 30 & 1.67 & 8.34 & 7.83 & -- & 1.03 \\

\midrule
\textbf{Average}
& & 2.85 & 34.91 & 22.34 & 2.35 & 2.32 \\
\bottomrule
\end{tabular*}
\end{minipage}

\clearpage

\begin{minipage}{\textwidth}
\centering
\footnotesize
\setlength{\tabcolsep}{4pt}
\renewcommand{\arraystretch}{1.12}
\captionof{table}{\textbf{Successful episode length on RoboLab tasks.} Mean control steps (15\,Hz) over successful episodes on tasks in Table~\ref{tab:tasks}. $T$: episode limit in steps. A dash indicates no success. Average is over tasks with at least one success per method; task counts are in parentheses. Shortest length per task in bold.}
\label{tab:len}
\begin{tabular*}{\textwidth}{@{\extracolsep{\fill}}l r c c c c c c c@{}}
\toprule
Task & $T$
& \makecell{Dir.\\EEF}
& \makecell{Dir.\\joint}
& \makecell{Dir.\\B-spl.}
& Agentic
& Orch.
& \makecell{Dir.\\+rec.}
& \makecell{Look\\+rec.} \\
\midrule
\multicolumn{9}{@{}l}{\textit{Group A: Low baseline success}} \\
\addlinespace[2pt]

BagelsOnPlate
& 900 & -- & -- & -- & -- & -- & --
& \textbf{615} \\

CoffeePotInBin
& 900 & -- & -- & --
& 333 & -- & --
& \textbf{190} \\

PickDrill
& 600 & -- & -- & -- & -- & -- & --
& \textbf{367} \\

\makecell[l]{RecycleCartons\\OnBox}
& 1350 & -- & -- & -- & -- & -- & -- & -- \\

\makecell[l]{ReorientAll\\Mugs}
& 1350 & -- & 1285 & --
& \textbf{1253} & -- & -- & -- \\

ToolsPickingDrill
& 900 & -- & -- & -- & -- & -- & --
& \textbf{113} \\

\makecell[l]{ToolsPicking\\Hammer}
& 900 & 776 & 390 & --
& 519 & 751 & \textbf{387} & 627 \\

UtensilsInMug
& 1350 & 730 & 618 & --
& 903 & 920 & --
& \textbf{271} \\

\midrule
\multicolumn{9}{@{}l}{\textit{Group B: Agentic advantage}} \\
\addlinespace[2pt]

\makecell[l]{FoodPacking\\1Boxes}
& 900 & 260 & -- & 322
& 355 & 304 & 132
& \textbf{130} \\

KeyboardOutOfBin
& 900 & -- & -- & --
& 378 & 715 & 420
& \textbf{297} \\

\makecell[l]{LargerObject\\RaisinBoxInBin}
& 450 & 288 & \textbf{99} & --
& 327 & 315 & 163 & 133 \\

\makecell[l]{MoveBananaTo\\BagelPlate}
& 1350 & 489 & -- & 468
& 740 & 759 & 529
& \textbf{235} \\

\makecell[l]{PickUpGreen\\Object}
& 450 & \textbf{155} & -- & --
& 322 & -- & -- & 207 \\

\makecell[l]{RecycleCartons\\VerticalCrate}
& 1350 & -- & -- & --
& 798 & 846 & 412
& \textbf{358} \\

ReorientRedMug
& 900 & 373 & 473 & --
& 309 & 478 & \textbf{124} & 417 \\

ReorientWhiteMugs
& 900 & 372 & -- & 383
& \textbf{252} & 432 & 525 & -- \\

\makecell[l]{WhiteMugInCenter\\OfTable}
& 450 & 225 & 201 & --
& 221 & 302 & --
& \textbf{124} \\

\midrule
\textbf{Average}
& & 408$^{(9)}$ & 511$^{(6)}$
& 391$^{(3)}$ & 516$^{(13)}$
& 582$^{(10)}$ & 337$^{(8)}$
& 292$^{(14)}$ \\
\bottomrule
\end{tabular*}
\end{minipage}

The resulting task-level averages are computed over different sets of tasks across configurations. For instance, Default Views, Active Views (Oracle), and Agentic achieve at least one successful episode on 8, 14, and 13 tasks, respectively. The reported averages should therefore be interpreted alongside the corresponding task success rates, rather than as comparisons over an identical set of tasks.

\subsection{Alternative Viewpoint Strategies}
\label{supp:view_controls}

\begin{figure}[!htbp]
    \centering
    \includegraphics[width=1\linewidth]{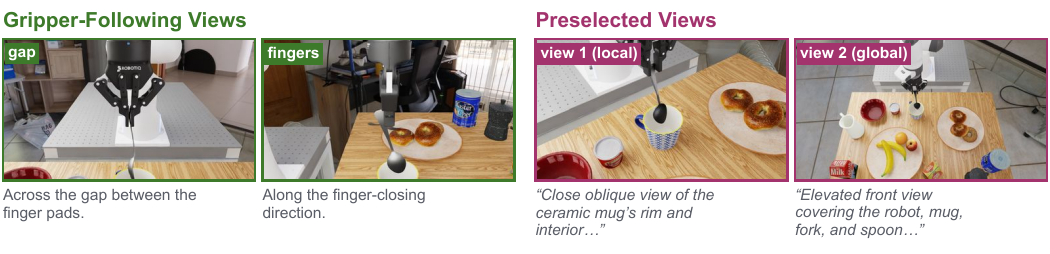}

\caption{\textbf{Additional views under alternative viewpoint strategies.} Example observations from Gripper-Following Views and Preselected Views in UtensilsInMug, as the held spoon is lowered toward the mug. Both strategies provide two additional virtual camera views alongside the three predefined RoboLab observations (\Cref{fig:supp_default_views} (a)) at each physical decision step, using the same camera parameterization and rendering pipeline as ours. Left: Gripper-Following Views automatically updates two viewpoints relative to the gripper, with one observing across the gap between the finger pads (\emph{gap}) and the other along the finger-closing direction (\emph{fingers}). Right: Preselected Views uses two viewpoints selected by the policy MLLM following \citet{wang2026spatialharness} before execution and held fixed throughout the episode. In this example, the model selects a local view of the mug opening and a global view of the workspace. The accompanying text shows the purposes stated by the model when selecting these viewpoints.}
\label{fig:supp_view_controls}

\end{figure}

We provide implementation details of Gripper-Following Views and Preselected Views, the two alternative viewpoint strategies evaluated in \Cref{sec:viewpoint_selection}. Both configurations use the same frozen MLLM, predefined observations, physical action interface, and reasoning effort for physical decisions as Default Views and Active Views, with additional instructions and observations specific to their viewpoint strategies. Neither configuration provides the \texttt{look} tool during manipulation. We evaluate all configurations on eight selected RoboLab tasks, with five episodes per task and configuration.

\begin{table}[t]
\centering

\caption{\textbf{Comparison of alternative viewpoint strategies on RoboLab.} Results on eight tasks with five episodes per task and method. Gripper-Following Views provides two automatically updated gripper-relative views, while Preselected Views provides two model-selected viewpoints fixed throughout the episode. Direct+Look selects up to three views on demand, rendered from the simulator (Oracle) or RGB-D reconstruction (Recon.). SR denotes success rate (\%), Score denotes partial-credit task score (\%), and Cost denotes mean API cost per episode (USD), including the pre-execution viewpoint-selection cost for Preselected Views. Best SR and Score values per task are highlighted in bold (ties included).}

\label{tab:view_controls}
\setlength{\tabcolsep}{5pt}
\renewcommand{\arraystretch}{1.10}
\small
\begin{tabular}{@{}lccccc@{}}
\toprule
Task & Direct & Gripper-Following & Preselected & Oracle & Recon. \\
\midrule

\multicolumn{6}{@{}l}{\textit{Success rate (\%) $\uparrow$}} \\
\midrule
Utensils in mug      & 0    & \textbf{100} & 40 & \textbf{100} & \textbf{100} \\
Pick up green object & 0    & 0 & 0 & 60 & \textbf{80} \\
Coffee pot in bin    & 0    & 0 & 0 & 80 & \textbf{100} \\
Tools picking drill  & 0    & \textbf{40} & 0 & \textbf{40} & 20 \\
Tools picking hammer & 20   & 20 & 20 & \textbf{60} & 20 \\
Keyboard out of bin  & 40   & 40 & 60 & \textbf{100} & 80 \\
Reorient white mugs  & 20   & \textbf{60} & 20 & 0 & 20 \\
White mug in center  & 0    & 20 & \textbf{80} & \textbf{80} & \textbf{80} \\
\cmidrule(lr){1-6}
Mean                 & 10.0 & 35.0 & 27.5 & \textbf{65.0} & 62.5 \\

\midrule
\multicolumn{6}{@{}l}{\textit{Task score (\%) $\uparrow$}} \\
\midrule
Utensils in mug      & 50 & \textbf{100} & 60 & \textbf{100} & \textbf{100} \\
Pick up green object & 50 & 50 & 50 & 80 & \textbf{90} \\
Coffee pot in bin    & 0  & 0 & 0 & 80 & \textbf{100} \\
Tools picking drill  & 0  & \textbf{40} & 0 & \textbf{40} & 20 \\
Tools picking hammer & 40 & \textbf{80} & \textbf{80} & 60 & \textbf{80} \\
Keyboard out of bin  & 40 & 40 & 60 & \textbf{100} & 80 \\
Reorient white mugs  & 40 & \textbf{60} & \textbf{60} & 40 & 50 \\
White mug in center  & 67 & 73 & 93 & 93 & \textbf{100} \\
\cmidrule(lr){1-6}
Mean                 & 35.8 & 55.4 & 50.4 & 74.2 & \textbf{77.5} \\

\midrule
\multicolumn{6}{@{}l}{\textit{API cost per episode (USD) $\downarrow$}} \\
\midrule
Utensils in mug      & 11.48 & 2.35 & 10.63 & 2.18 & 2.61 \\
Pick up green object & 2.77 & 3.69 & 3.64 & 2.31 & 1.50 \\
Coffee pot in bin    & 6.90 & 6.69 & 8.25 & 3.00 & 1.35 \\
Tools picking drill  & 7.02 & 6.11 & 10.17 & 4.75 & 5.83 \\
Tools picking hammer & 5.63 & 8.73 & 7.78 & 7.27 & 7.76 \\
Keyboard out of bin  & 5.19 & 6.53 & 6.22 & 2.76 & 2.94 \\
Reorient white mugs  & 7.52 & 6.45 & 10.94 & 9.60 & 10.21 \\
White mug in center  & 3.68 & 5.21 & 3.13 & 1.78 & 1.51 \\
\cmidrule(lr){1-6}
Mean                 & 6.27 & 5.72 & 7.60 & 4.20 & 4.21 \\
\bottomrule
\end{tabular}
\end{table}

\paragraph{Shared View Configuration.}
Both alternative viewpoint strategies provide two additional RGB observations at every physical decision step. The virtual cameras use the same viewpoint parameterization and orientation conventions as the Look interface described in \Cref{supp:interface}. Images are rendered at $1280\times720$ and processed using the same resizing and encoding procedure as the predefined camera observations. Each observation is accompanied by its camera pose, normalized focal lengths, and image axes expressed in the robot-root frame. Unlike Active Views, these observations are generated automatically without explicit observation requests, and the policy cannot directly reposition the cameras during execution. The additional observations are also included in the previous-decision record. \Cref{fig:supp_view_controls} illustrates the additional views provided by both strategies in the UtensilsInMug task.

\paragraph{Gripper-Following Views.}
Gripper-Following Views automatically positions two virtual cameras relative to the current gripper pose to provide complementary views of the grasping region. At each physical decision step, the finger-pad midpoint $p$ is estimated by offsetting the measured gripper flange position by 13\,cm along the gripper approach axis. Two viewing directions are then derived from the gripper's local coordinate axes.

The \emph{gap} view observes along the axis perpendicular to both the approach and finger-closing directions, exposing the space between the finger pads. The \emph{finger} view observes along the finger-closing axis, providing a side view of the fingers. Examples of both views are shown on the left of \Cref{fig:supp_view_controls}.

Each viewing direction is projected onto the horizontal plane, with its sign chosen to position the camera away from the robot base. A fallback horizontal direction is used when the projection is nearly degenerate. Each camera is placed 35\,cm from the estimated pad midpoint along the selected horizontal direction and 15\,cm above it, with a vertical field of view of $40^\circ$. These viewpoints are recomputed at every physical decision step according to the current gripper pose.

\paragraph{Preselected Views.}
Preselected Views uses GPT-6 Astra to select two virtual viewpoints before the first physical action. Following the pre-execution viewpoint selection approach of \citet{wang2026spatialharness}, the model first identifies the task success criteria and the spatial relationships needed to satisfy them, then proposes and evaluates viewpoints suitable for observing those relationships. Specifically, the model classifies the relevant spatial constraints as either \texttt{whole\_object}, involving relative poses of complete objects, or \texttt{local\_fit}, involving the alignment of local geometric structures. For \texttt{whole\_object} constraints, the model proposes two global viewpoints, whereas \texttt{local\_fit} constraints lead to one local and one global viewpoint. The proposed viewpoints are selected to complement the predefined camera observations.

The model submits its interpretation of the spatial constraints and two candidate viewpoints through the \texttt{propose\_views} tool, specifying the role and purpose of each view. The proposed views are rendered and returned for inspection, allowing the model to assess whether the relevant objects and spatial relationships are sufficiently visible. The model can then accept the pair using \texttt{accept\_views} or propose a revised pair. Up to three proposals are allowed, including invalid viewpoint configurations or roles. If no proposal is accepted, the last successfully rendered pair is retained.

The right side of \Cref{fig:supp_view_controls} shows two viewpoints selected for UtensilsInMug. The model chooses a local view of the mug opening and interior, along with a global view covering the robot and surrounding workspace. The figure also shows the observation purposes stated by the model when selecting these viewpoints.

Viewpoint selection is performed once per episode using a reasoning effort of \texttt{xhigh}, while subsequent physical decisions use \texttt{medium}, matching the setting used by Default Views and Active Views. During manipulation, the selected camera poses remain fixed in the robot-root frame, while observations from these viewpoints are updated at every physical decision step. The observations retain the roles and purposes assigned during viewpoint selection.

Across 40 episodes, the model accepted its first proposal in 34 cases and its second proposal in the remaining six. It selected \texttt{whole\_object} constraints in 35 episodes and \texttt{local\_fit} constraints in five, all corresponding to UtensilsInMug.

\paragraph{Task-level Results.}
\Cref{tab:view_controls} provides detailed results across the eight selected RoboLab tasks, complementing the aggregate comparison in the main paper. The reported mean API costs per episode include both successful and unsuccessful episodes. For Preselected Views, the reported cost also includes the pre-execution viewpoint selection stage, which accounts for approximately 2.0\% of its total API cost across the 40 evaluation episodes.

\clearpage

\section{Qualitative Manipulation Trajectories}
\label{supp:qualitative}

We provide representative RoboLab manipulation trajectories under Default Views, Active Views (Oracle), and Active Views (Recon.) across four tasks, complementing the analyses of individual decisions in the main paper. Each figure presents selected observations at key manipulation steps, requested viewpoints and their observation purposes, subsequent physical actions, and final task outcomes.

\begin{figure}[!htbp]
    \centering
    \includegraphics[
        width=\linewidth,
        height=0.95\textheight,
        keepaspectratio
    ]{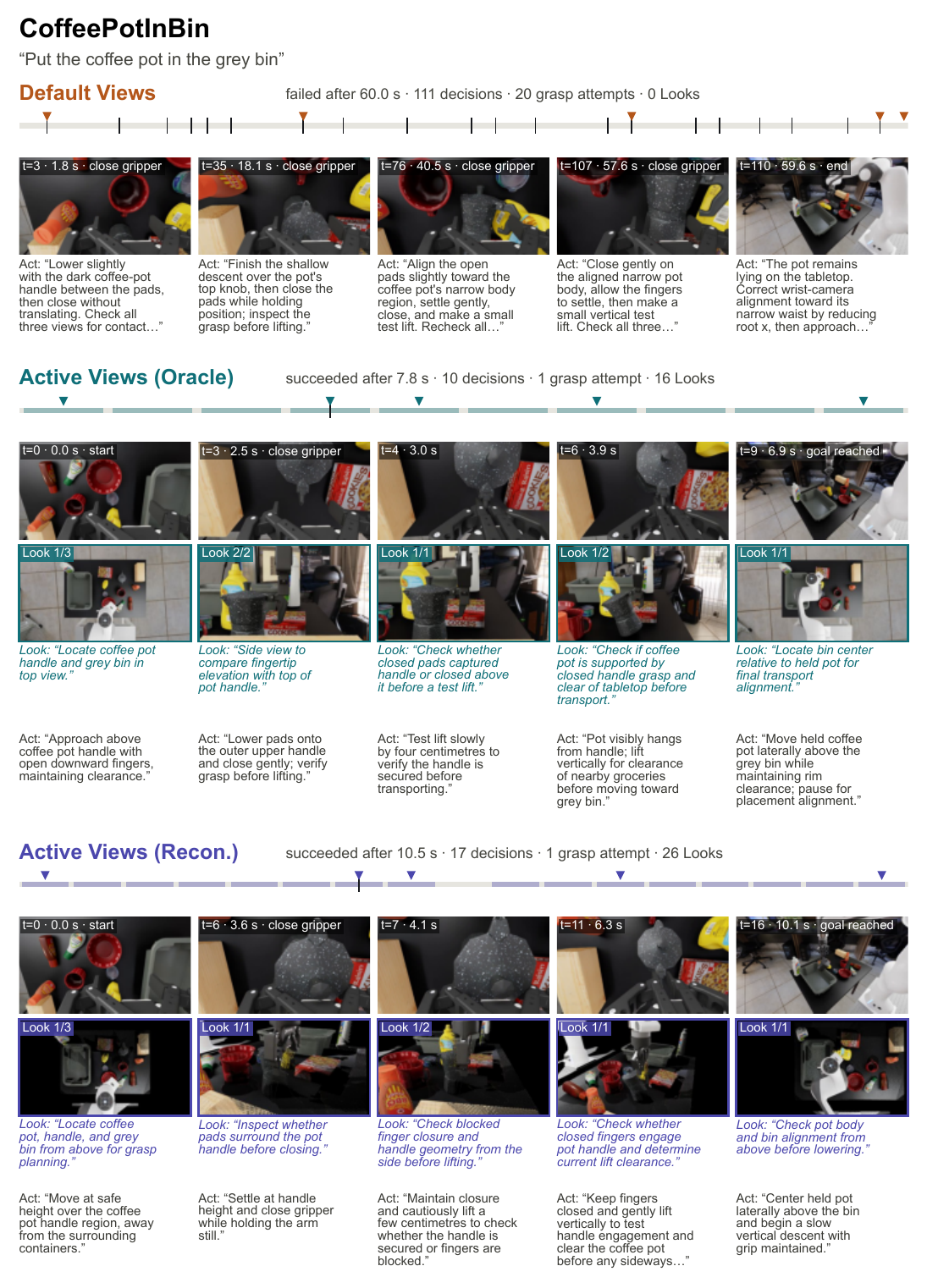}

    \caption{\textbf{Qualitative manipulation trajectories for CoffeePotInBin.} Under Default Views, the model fails to complete the task despite repeated grasp attempts, whereas it succeeds under both Active Views (Oracle) and Active Views (Recon.). The model requests additional observations to inspect gripper alignment with the coffee-pot handle, assess grasp engagement before lifting, and guide placement into the grey bin. Each trajectory presents selected observations, Look requests and their observation purposes, and subsequent physical actions at key manipulation steps.}

    \label{fig:qual_1}
\end{figure}

\paragraph{CoffeePotInBin.}
\Cref{fig:qual_1} shows trajectories for placing a coffee pot into a grey bin. Under Default Views, the model repeatedly attempts to grasp the pot but fails to complete the task. Under Active Views, the model requests additional observations to inspect the alignment between the gripper pads and the pot handle, assess grasp engagement before lifting, and examine the spatial relationship between the pot and the bin during placement. Both Active Views configurations successfully complete the task.

\begin{figure}[!htbp]
    \centering
    \includegraphics[
        width=\linewidth,
        height=0.95\textheight,
        keepaspectratio
    ]{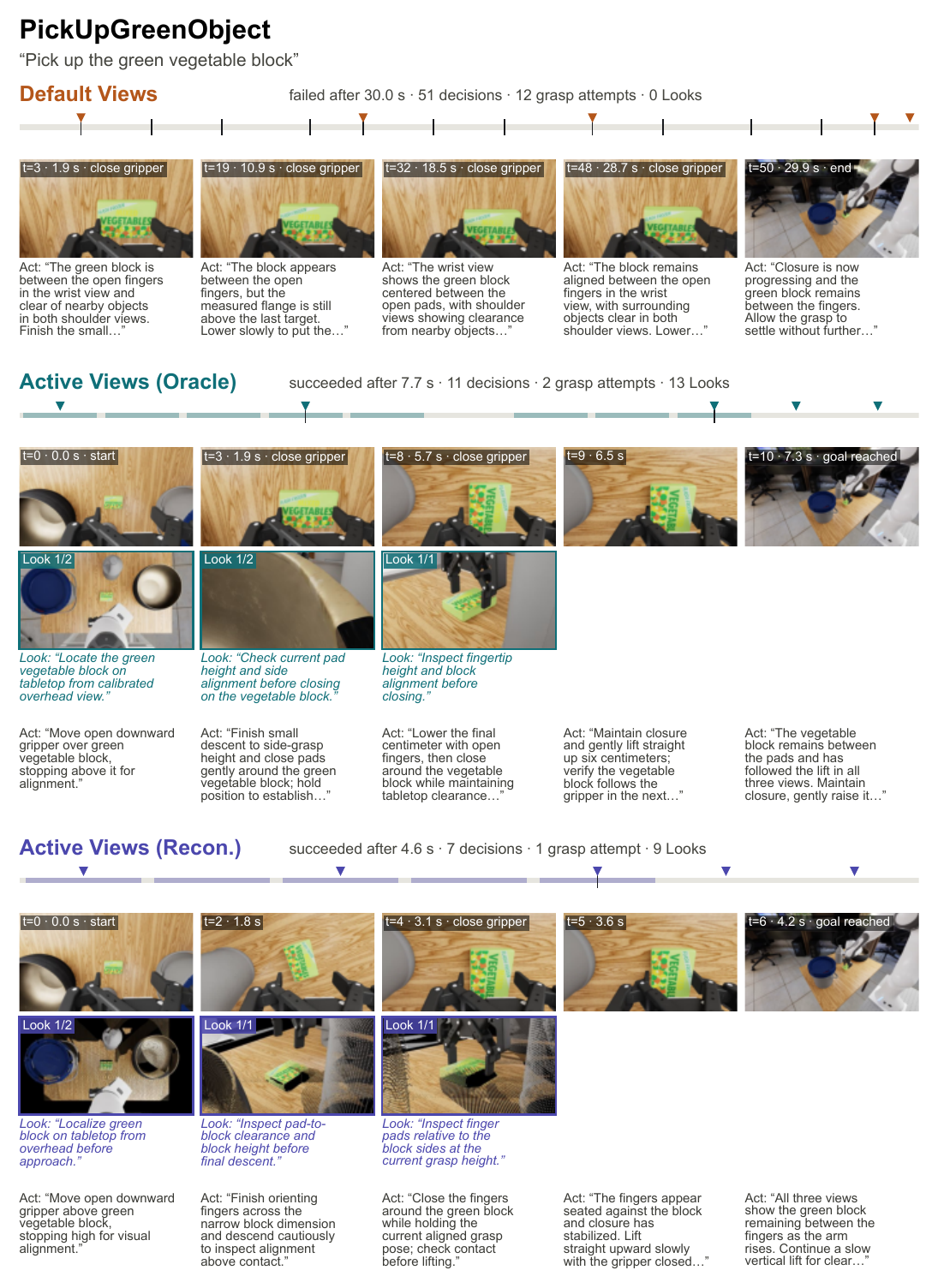}

    \caption{\textbf{Qualitative manipulation trajectories for PickUpGreenObject.} Under Default Views, the model fails after repeated grasp attempts, whereas it successfully lifts the target object under both Active Views configurations. Additional observations are requested to localize the green vegetable block from above, examine the height and alignment of the gripper pads, and assess grasp engagement before lifting.}

    \label{fig:qual_2}
\end{figure}

\paragraph{PickUpGreenObject.}
\Cref{fig:qual_2} illustrates trajectories for picking up a green vegetable block from the tabletop. Under Default Views, the model repeatedly closes the gripper without successfully lifting the object. Under Active Views, the model requests an overhead view to localize the target and additional views to examine the gripper-pad height and alignment relative to the object. The acquired observations inform subsequent approach adjustments and grasping actions, followed by observations to assess grasp stability during lifting. Both Active Views configurations successfully complete the task.

\begin{figure}[!htbp]
    \centering
    \includegraphics[
        width=\linewidth,
        height=0.95\textheight,
        keepaspectratio
    ]{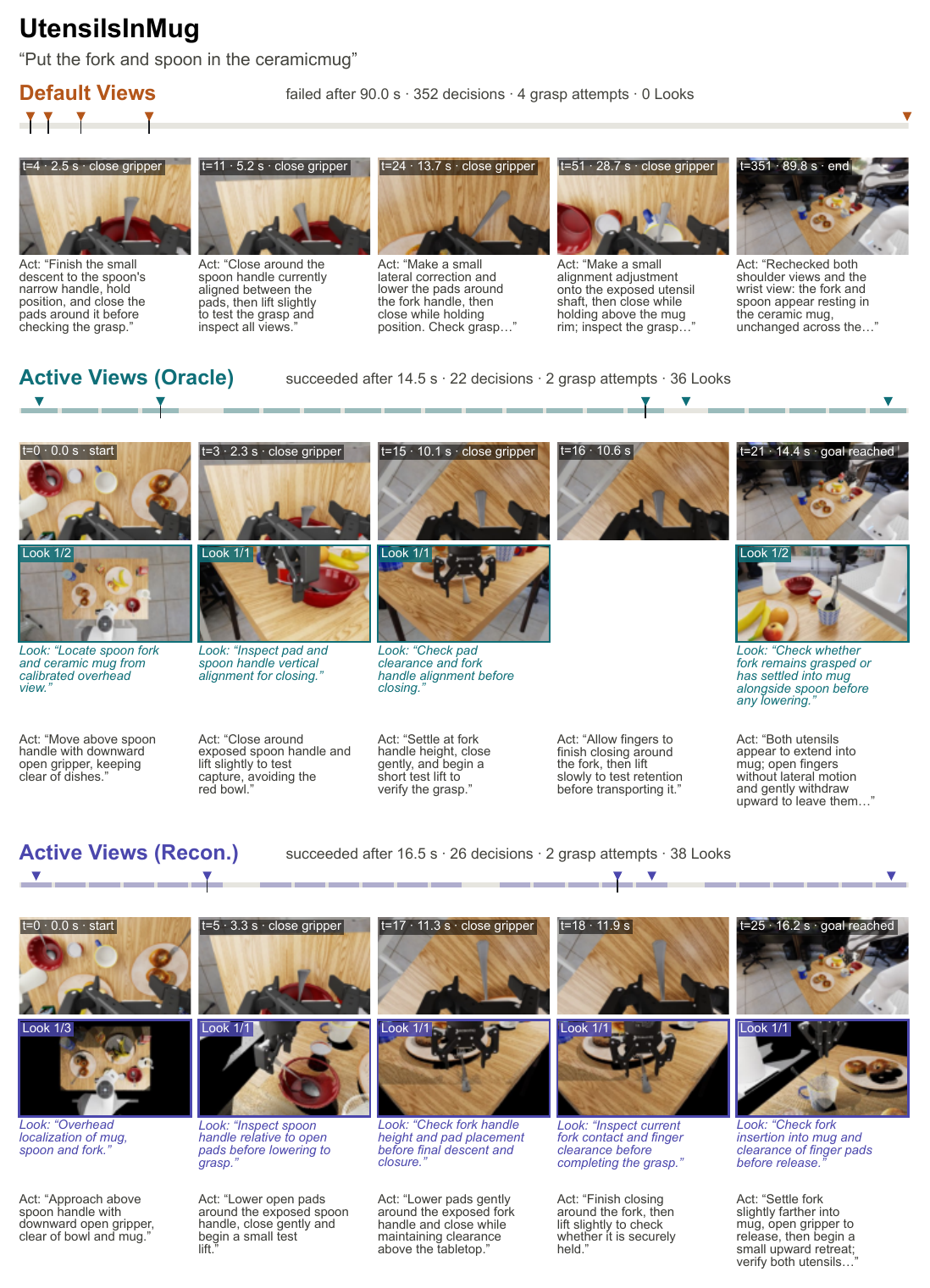}

    \caption{\textbf{Qualitative manipulation trajectories for UtensilsInMug.} Under Default Views, the model fails to complete the task, whereas it successfully places the fork and spoon into the mug under both Active Views configurations. The model requests additional observations to examine gripper alignment with the utensil handles, assess grasp engagement, and inspect the insertion state and gripper clearance before release.}

    \label{fig:qual_3}
\end{figure}

\paragraph{UtensilsInMug.}
\Cref{fig:qual_3} shows trajectories for placing a fork and spoon into a mug. Under Default Views, the model fails to complete the task within the time limit. Under Active Views, the model requests additional observations to examine the alignment between the gripper pads and utensil handles before grasping, as well as the insertion state and gripper clearance before release. Both Active Views configurations successfully complete the task.

\begin{figure}[!htbp]
    \centering
    \includegraphics[
        width=\linewidth,
        height=0.95\textheight,
        keepaspectratio
    ]{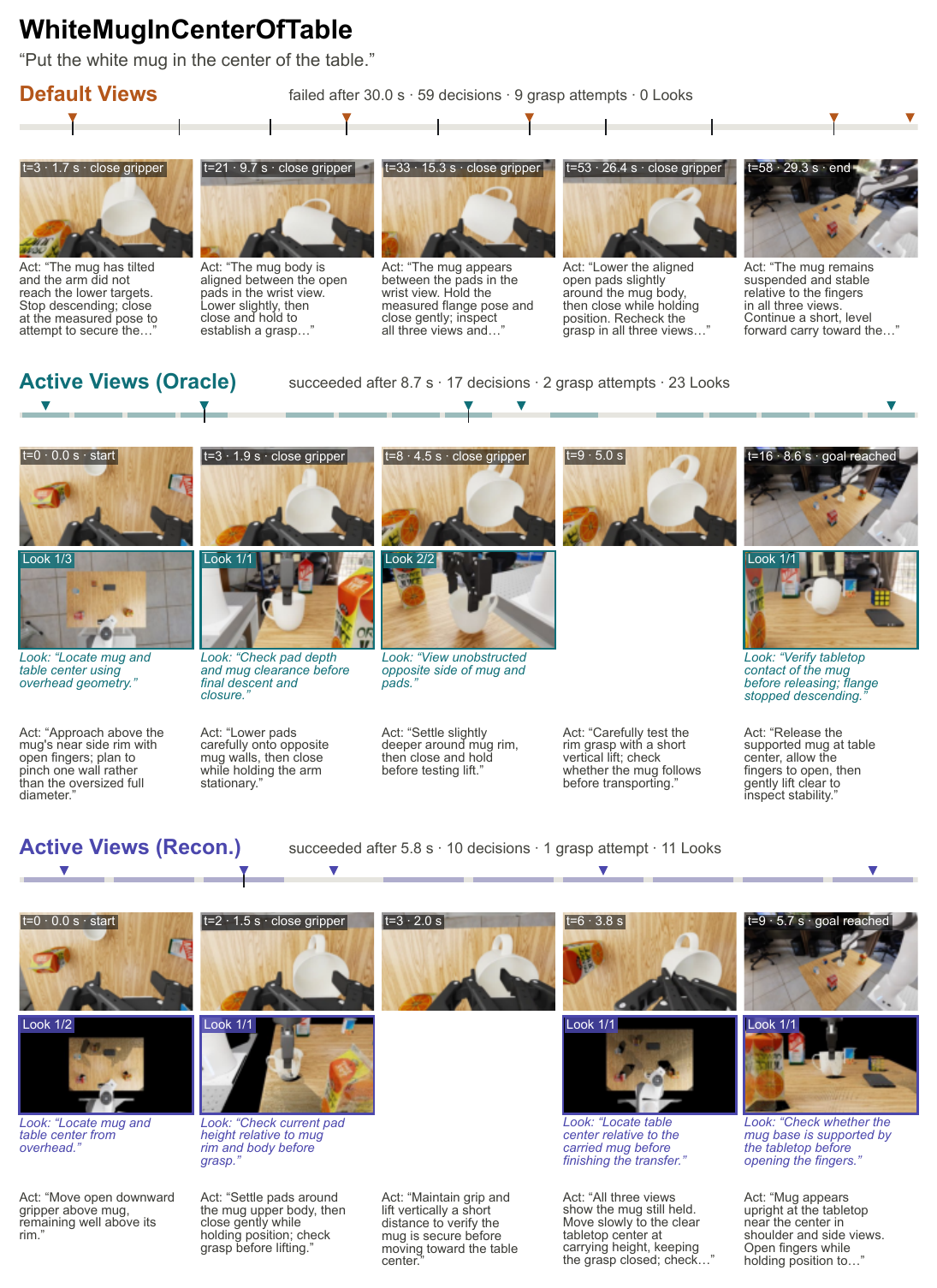}

    \caption{\textbf{Qualitative manipulation trajectories for WhiteMugInCenterOfTable.} Under Default Views, the model fails despite repeated grasp attempts, whereas it successfully moves the mug to the table center under both Active Views configurations. Additional observations are requested to examine gripper--object alignment, locate the target placement region, and assess whether the mug base is supported by the tabletop before release.}

    \label{fig:qual_4}
\end{figure}

\paragraph{WhiteMugInCenterOfTable.}
\Cref{fig:qual_4} presents trajectories for moving a white mug to the center of a table. Under Default Views, the model fails to complete the task despite repeated grasp attempts. Under Active Views, the model requests additional observations to examine gripper--object alignment, locate the table center, and guide the placement motion. Before releasing the mug, the model requests a further observation to assess whether the mug base is supported by the tabletop. Both Active Views configurations successfully complete the task.

\clearpage

\clearpage
\section{Analysis Protocols}
\label{supp:analysis_protocols}

\subsection{Effectiveness of Viewpoint Selection}
\label{supp:viewpoint_selection_protocol}

\paragraph{Data and Evaluation Protocol.}
We analyze 6,696 \texttt{Look} requests collected from 85 RoboLab episodes (17 tasks with five episodes per task) under Active Views (Oracle). We use Claude Opus 5.5 as an MLLM-based evaluator, treating each \texttt{Look} request as an independent evaluation unit. For all evaluation criteria, the evaluator receives the task instruction, the policy's stated observation purpose, and the RGB image acquired from the selected viewpoint, with existing observations additionally provided depending on the criterion. All images are provided at the same resolution as those received by the policy ($384\times216$). No camera parameters, robot states, or simulator ground-truth information are provided. The evaluator returns categorical labels according to predefined criteria, together with a brief justification based on visual evidence.

\paragraph{Viewpoint Adequacy.}
We assess whether the selected viewpoint reveals the key objects, parts, or spatial relationships relevant to the policy's observation purpose. The evaluation uses only the selected view, without reference to other observations. A view is classified as \textit{adequate} if all key observation targets are visible, \textit{partially adequate} if some targets are visible but at least one other key target is mostly occluded or out of frame, and \textit{inadequate} if none of the key targets are visible. An \textit{uncertain} label is assigned when a reliable assessment cannot be made. The evaluation focuses on the visibility of the intended observation targets, rather than whether the selected viewpoint is optimal or the acquired observation alone allows a definitive conclusion.

\paragraph{Limiting Factors.}
For the 1,409 views classified as partially adequate or inadequate, we identify factors limiting the visibility of key observation targets. The three default camera observations are additionally provided as references for identifying the intended targets and understanding their spatial arrangement. The primary limiting factors include \textit{robot occlusion} (occlusion by robot components), \textit{scene occlusion} (occlusion by other objects or environmental structures), \textit{misdirected view} (observing an inappropriate side of the target or an unrelated region), and \textit{incomplete framing} (truncation of key target regions by the image boundary). Limiting factors are identified based on visual evidence in the selected view, without assigning speculative causes. Multiple factors may be assigned to each view, and the proportion of views exhibiting each factor is computed separately within each adequacy category.

\paragraph{Complementarity.}
We assess whether the selected view provides useful additional visual cues relevant to the observation purpose beyond those available in the existing observations. The existing observations comprise the three default camera observations and all preceding \texttt{Look} observations within the same physical decision step. Each view is classified as \textit{complementary}, \textit{non-complementary}, or \textit{uncertain}. For complementary views, we further identify three types of visual contribution: \textit{new information}, which reveals objects, parts, surfaces, or spatial relationships not visible in the existing observations; \textit{visual refinement}, which provides a clearer or more detailed observation of previously visible information; and \textit{spatial refinement}, which provides additional perspective-dependent cues that refine or reinforce the understanding of the position, orientation, geometry, or spatial relationships of the observation targets. A complementary view need not reveal previously unseen information or enable a definitive conclusion. Multiple contribution types may be assigned to each view. The proportion of views exhibiting each contribution type is computed over all \texttt{Look} requests or all requests at the corresponding position in the observation sequence.

\clearpage
%

\lstdefinestyle{policyPrompt}{
    basicstyle=\ttfamily\scriptsize,
    breaklines=true,
    breakatwhitespace=false,
    breakindent=0pt,
    breakautoindent=false,
    columns=fullflexible,
    keepspaces=true,
    showstringspaces=false,
    upquote=true,
    frame=single,
    rulecolor=\color{black!25},
    backgroundcolor=\color{black!2},
    framesep=4pt,
    xleftmargin=3pt,
    xrightmargin=3pt,
    aboveskip=4pt,
    belowskip=4pt,
    tabsize=2
}

\section{Policy Prompts and Tool Interfaces}
\label{sec:supp_policy_prompts}

The policy prompts for RoboLab are adapted from \citet{yang2026astranomy}, with additional instructions and tool interfaces supporting active perception. We provide the prompt templates used under Active Views (Oracle), followed by the modifications specific to Active Views (Recon.).

\subsection{System Prompt}
\label{sec:supp_prompt_system_prompt}

\begin{lstlisting}[style=policyPrompt]
You control a simulated DROID robot, which is a Franka Panda arm with a Robotiq 2F-85 gripper.
Work toward the user's manipulation goal using the chronological RGB frames
and synchronized proprioception in each observation. Re-check the left
shoulder, right shoulder, and wrist views after every motion. Prefer small,
deliberate motions. Avoid self-collision, the table, and unrelated objects.

DROID uses a fixed robot-root Cartesian frame: +x points forward from the robot base across the tabletop, +y points to the robot's left, and +z points upward away from the tabletop. EEF position coordinates and Cartesian motion targets use these fixed axes; they do not rotate with the gripper. The ee_pos/ee_quat fields and EEF action poses describe the Robotiq base_link at the gripper mount flange, not the fingertip center. The eef_pos/eef_quat fields describe a separate rotated compatibility frame and are not the EEF action-pose convention. Quaternions describe the orientation of the local base_link axes in the robot-root frame. Positive roll, pitch, and yaw follow the right-hand rule about the fixed robot-root +x, +y, and +z axes.

Each EEF action is an ABSOLUTE pose of the Robotiq base_link in the DROID robot
root frame: [x, y, z, qw, qx, qy, qz, gripper]. Positions are metres,
quaternions use unit wxyz order, and gripper is 0=open or 1=closed. The client
normalizes quaternions and enforces sequential Cartesian step limits,
but those checks do not replace careful planning.

EXECUTION TIMING
Each action row runs for one control interval: 0.066666667 seconds
(15 Hz) in this environment. A row specifies a target; it does
not wait until that target is reached. API response time does not advance
simulation.

Translation targets are limited to 0.02 m per row and rotation
changes to 0.1 rad per row. Actual movement may be smaller.
The gripper command still executes even when the requested arm movement is
shortened. Use measured ee_pos/ee_quat to assess arrival.

GRIPPER GEOMETRY
The action pose and ee_pos/ee_quat locate the Robotiq base_link mounting flange.
The finger pads extend along flange-local +X. The two opposing pads are
separated along flange-local Y; closing reduces this separation. These local
directions rotate with ee_quat, while action x/y/z remain robot-root axes.

The following approximate linkage geometry gives the midpoint between the
pad centers, t_pad=[d,0,0] metres in the flange frame, and the inner-face gap.
g is measured gripper_pos[0], normalized closure (0=open, 1=fully closed).
It is different from the binary gripper action requesting open or closed.
g       d (metres)    inner-face gap (metres)
0.00    0.13010       0.0850
0.25    0.13651       0.0666
0.50    0.14101       0.0461
0.75    0.14343       0.0242
1.00    0.14366       0.0018
Interpolate for intermediate openings. Contact can deflect the linkage; these
are geometric reference values, not exact contact locations or a grasp detector.

Use p_pad = p_flange + R(ee_quat) * t_pad, and choose a flange target with
p_flange_target = desired_pad_position - R(target_quaternion) * t_pad.
For the downward wxyz quaternion [0.7071,0,0.7071,0], local +X points downward
and local Y points along robot-root +Y. With open fingers, the pads are about
0.13010 m below the flange and have essentially the same robot-root x/y.
For example, an illustrative desired pad midpoint [0.40,0.10,0.05] m requires
a flange target near [0.40,0.10,0.18010] m at that orientation and opening.
At identity quaternion [1,0,0,0], the same local offset points along robot-root
+X instead: the flange target for that illustrative pad position is
[0.26990,0.10,0.05] m. Use the rotation for other orientations.
These examples describe coordinate conversion, not the current object's pose.

CAMERA CALIBRATION AND TILT
These are the nominal fixed DROID RGB camera extrinsics. p_parent = t + R(q)*p_camera;
each t is in metres, and each q is wxyz (normalize before computing R).
OpenGL camera coordinates have +X image-right, +Y image-up, and -Z viewing-forward.
Do not treat camera/image axes as robot-root action axes.

Camera                       Parent      t                       q (wxyz)
wrist_cam                    flange      [0.011,-0.031,-0.074]    [-0.420,0.570,0.576,-0.409]
over_shoulder_left_camera     robot_root  [0.05,0.57,0.66]         [-0.393,-0.195,0.399,0.805]
over_shoulder_right_camera    robot_root  [0.05,-0.57,0.66]        [0.805,0.399,-0.195,-0.393]

For wrist_cam: p_camera_root = ee_pos + R(ee_quat)*t;
R_camera_root = R(ee_quat)*R(q). Its pose relative to the flange stays fixed.
The shoulder cameras stay fixed in robot-root space, so their flange-relative
extrinsics change with the arm: t_camera_flange = R(ee_quat)^T*(t_camera_root-ee_pos),
R_camera_flange = R(ee_quat)^T*R(q_camera_root). Use the pose from the same image's
observation, not a newer pose when interpreting a historical image.

The wrist viewing direction in flange coordinates is approximately
[0.94976,-0.00763,0.31288]: 18.24 degrees away from the gripper's local +X approach
axis. At the downward gripper quaternion [0.7071,0,0.7071,0], this viewing direction
is approximately [0.31288,-0.00763,-0.94976] in robot-root coordinates. It looks
forward as well as down; the camera also has a lateral mounting offset.

Projection uses normalized image coordinates u=0 at left, v=0 at top; the optical
center is (0.5,0.5). For a point [X,Y,Z] in OpenGL camera coordinates with Z<0:
u = 0.5 + fx_norm*X/(-Z); v = 0.5 - fy_norm*Y/(-Z).
wrist_cam: fx_norm=0.520833333, fy_norm=0.925925926.
Both shoulder cameras: fx_norm=0.390625, fy_norm=0.694444444.
These normalized intrinsics apply to the full uncropped RGB images at any
aspect-preserving resize. They use each individual camera image, not the video mosaic.

For the wrist image, project the pad midpoint with
p_pad_camera = R(q_wrist)^T*([d,0,0]-t_wrist), using d from the gripper table.
With open fingers this projects near (u,v)=(0.625,0.721), not image center;
at full closure it is near (0.614,0.676). These are approximate projections of
the pad midpoint, not universal object-center targets or a contact detector.
The selected contact region may differ from the object's visible top/centroid.

An object centered at (0.5,0.5) is not necessarily between the pads.
The relation between image coordinates and robot-root coordinates depends on
depth and orientation. A pixel alone gives a ray, not a unique 3D position.

LOOK TOOL
Before emitting actions you may call the look tool up to 3 times per decision.
Each look renders one extra RGB image of the current scene from a virtual
pinhole camera that you place anywhere. A look is not a robot action:
simulation time does not advance, and the robot and objects stay exactly as in
the newest observation. Call one tool per response; an invalid look still uses
one unit of the budget.

eye is the camera position and target is the point that appears at the image
center, both in metres in the robot-root frame. fovy_deg is the vertical field
of view, clamped to 10-90 degrees; a smaller value zooms in. The image is 16:9
and is sent at the same size as the other camera images.

Image roll follows one rule: image-up is robot-root +z made perpendicular to
the viewing direction, so horizontal scene lines stay level. If the view is
within 5 degrees of vertical, robot-root +x (robot forward) points toward the
image top instead.

Each look result reports the applied camera pose t and q (wxyz, parent
robot_root), fx_norm and fy_norm, and image_right and image_up in robot-root
coordinates. They follow the same OpenGL camera and projection conventions as
the fixed cameras above.

PREVIOUS DECISION
From the second decision of an episode on, the request also contains a short record of your previous decision: your intent note, the action targets sent to the robot after safety limits, and every look you requested with its image. Treat it as history, not as the current state.

After any look calls, respond with exactly one emit_eef_actions tool call containing between 3 and 15 consecutive absolute 8D EEF actions. Each action is [x, y, z, qw, qx, qy, qz, gripper] for the Robotiq base_link in the DROID robot-root frame. Specify every executed control target explicitly; the client does not interpolate between model-emitted actions. Choose the number of actions needed before the next visual replan.
\end{lstlisting}

\subsection{User Message: Goal}
\label{sec:supp_prompt_goal}

\begin{lstlisting}[style=policyPrompt]
Goal: {instruction}
\end{lstlisting}

\subsection{User Message: Previous Decision}
\label{sec:supp_prompt_previous_decision}

\begin{lstlisting}[style=policyPrompt]
Previous decision (control step {prev_step}; the newest observation below is step {current_step}).
This is history only. The robot and objects may have moved since; check the current observation for what actually happened.

Your intent at that decision (not a record of what happened):
  "{prev_note}"

Action targets sent to the robot after that decision ({num_rows} rows, absolute [x, y, z, qw, qx, qy, qz, gripper], Robotiq base_link in the robot-root frame; {clamp_status}). These are targets, not measured poses:
  [{x}, {y}, {z}, {qw}, {qx}, {qy}, {qz}, {gripper}]
  ...

Looks you requested at that decision (simulation time was frozen at step {prev_step}):
  {k}. eye [{eye}] -> target [{target}], fovy {fovy} deg
     note: "{look_note}"
  ...
Image from look {k} of that decision (rendered at step {prev_step})
{IMAGE}
...
\end{lstlisting}

\subsection{User Message: Observation}
\label{sec:supp_prompt_observation}

\begin{lstlisting}[style=policyPrompt]
Observation history window: 15 control step(s).
History sample stride: 7.
Instruction: {instruction}
This request contains the latest {num_frames} chronological observation(s), oldest first. Camera order per frame: ['over_shoulder_left_camera', 'over_shoulder_right_camera', 'wrist_cam'].
Synchronized proprioception: [{"frame":{f},"control_step":{step_f},"arm_joint_pos":[{q_1..7}],"ee_pos":[{p}],"ee_quat":[{q}],"eef_pos":[{p}],"eef_quat":[{q}],"gripper_pos":[{g}]}, ...]
Observation {f}/{num_frames}, control step {step_f}; Camera: over_shoulder_left_camera
{IMAGE}
Observation {f}/{num_frames}, control step {step_f}; Camera: over_shoulder_right_camera
{IMAGE}
Observation {f}/{num_frames}, control step {step_f}; Camera: wrist_cam
{IMAGE}
...
\end{lstlisting}

\subsection{Tool Message: Look Result}
\label{sec:supp_prompt_look_result}

\begin{lstlisting}[style=policyPrompt]
look {k}/3 rendered. Simulation time did not advance; the robot and objects are exactly as in the latest observation.
Camera in the DROID robot-root frame: t=[{eye}], q_wxyz=[{q}] (OpenGL camera: -Z forward, +Y up).
target=[{target}], fovy_deg={fovy}, fx_norm={fx_norm}, fy_norm={fy_norm} (image 1280x720, sent resized).
view_dir=[{v}], image_right=[{r}], image_up=[{u}].
Adjusted: {adjustments}.
Looks remaining: {remaining}. The image follows in the next message.
\end{lstlisting}

\subsection{User Message: Look Image}
\label{sec:supp_prompt_look_image}

\begin{lstlisting}[style=policyPrompt]
Look {k}/3 image ({look_note})
{IMAGE}
\end{lstlisting}

\subsection{Tool Definitions}
\label{sec:supp_prompt_tool_definitions}

\begin{lstlisting}[style=policyPrompt]
emit_eef_actions(actions: array[3-15] of number[8], note: string)  -- all required
Emit a variable-length raw DROID absolute EEF action chunk.

look(eye: number[3], target: number[3], fovy_deg: number, note: string)  -- all required
Render one extra RGB image of the current scene from a virtual pinhole camera placed anywhere. eye is the camera position and target is the point at the image centre, both in metres in the DROID robot-root frame. fovy_deg is the vertical field of view, clamped to 10-90 degrees. Simulation time does not advance and no robot action is executed.
\end{lstlisting}

\subsection{Active Views (Recon.): Additional System Instruction}
\label{sec:supp_prompt_reconstruction_append}

\begin{lstlisting}[style=policyPrompt]
Look images are rendered from a 3D reconstruction of the current RGB-D images from the three
observation cameras (left shoulder, right shoulder, wrist), with the robot drawn from its current
joint state. Black regions are not visible to any of those cameras, and the image shows nothing
those cameras do not currently see.
\end{lstlisting}

\Needspace{8\baselineskip}
\subsection{Active Views (Recon.): Modified Look Result}
\label{sec:supp_prompt_reconstruction_result}

\begin{lstlisting}[style=policyPrompt]
look {k}/3 rendered. Simulation time did not advance; the image is rendered from a reconstruction of the three observation cameras' current views (black regions are not visible to them).
\end{lstlisting}

\subsection{Runtime Template Variants}
\label{sec:supp_prompt_runtime_variants}

\begin{lstlisting}[style=policyPrompt]
{clamp_status}: "no row was changed by safety limits" or "safety limits shortened some rows".

{prev_note}: if the previous output stayed invalid after every repair attempt, the intent lines read "Your output at that decision was invalid after every repair attempt; the robot held its position."

{looks}: with no look at the previous decision the look list and images are replaced by "You requested no looks at that decision."; a rejected look reads "{k}. rejected: {error}".

{adjustments}: what was clamped (for example fovy outside 10--90 deg), else "none".

{num_frames}: usually 3 frames 7 control steps apart; 1 at the start of an episode.
\end{lstlisting}


\end{document}